\pdfoutput=1
\PassOptionsToPackage{table}{xcolor}
\documentclass{article}
\usepackage[T1]{fontenc}
\usepackage{preprint,times}

\usepackage{amsmath,amsfonts,bm}

\usepackage{hyperref}
\usepackage{url}
\usepackage{graphicx}
\usepackage{wrapfig}

\usepackage{booktabs,pifont,multirow,makecell,array}
\usepackage{array,booktabs,amssymb}
\usepackage{xcolor}
\usepackage{caption}
\usepackage{enumitem}
\usepackage{needspace}

\definecolor{mrFail}{HTML}{D2691E}
\definecolor{mrPass}{HTML}{2A9D8F}
\definecolor{mrSparseA}{HTML}{EDF3FB}
\definecolor{mrSparseB}{HTML}{E4EDF8}
\definecolor{mrDenseA}{HTML}{F4F0FA}
\definecolor{mrDenseB}{HTML}{ECE6F6}
\definecolor{mrSynthA}{HTML}{FCF7EE}
\definecolor{mrSynthB}{HTML}{F7EFE1}
\definecolor{fgSlateT}{HTML}{E6EDF9}
\definecolor{fgApricotT}{HTML}{FBEADF}
\definecolor{fgRose}{HTML}{C4545A}

\newcommand{\mrBackbone}[1]{{\fontsize{5.5}{6.5}\selectfont\itshape #1}}
\definecolor{mrGain}{HTML}{FFE08A}
\newcommand{\mrGain}[1]{{\setlength{\fboxsep}{1pt}\colorbox{mrGain}{#1}}}

\title{Controlling False Discoveries via Auditing Scientific Agents }

\author{Ziang Liu$^{1}$\quad Ryan Ye$^{1}$\quad Yuan Sui$^{2}$\quad Lauren Hyoseo Yoon$^{2}$ \\
\textbf{Adriane Otopalik$^{3}$\quad Yisong Yue$^{2}$\quad Kristin Branson$^{3}$\quad Jennifer J. Sun$^{1}$} \\[4pt]
$^{1}$Cornell University\quad $^{2}$California Institute of Technology\quad $^{3}$HHMI Janelia Research Campus
}

\preprintfinalcopy
\hypersetup{pdftitle={Controlling False Discoveries via Auditing Scientific Agents},pdfauthor={Ziang Liu, Ryan Ye, Yuan Sui, Lauren Hyoseo Yoon, Adriane Otopalik, Yisong Yue, Kristin Branson, Jennifer J. Sun}}
\begin{document}

\maketitle
\lhead{Preprint}

\begin{abstract}
Scientific discovery agents can test hundreds of hypotheses on a single dataset, but the same agent typically decides what to report.
We evaluate five agent systems in synthetic and semi-synthetic environments with known ground truth.
Although the agents find many true candidates, 18--66\% of their reported claims are false.
To control false discoveries, we introduce \emph{audited discovery}, an agent-agnostic protocol that separates exploration from reporting.
The agent explores one portion of the data and registers candidate claims for an audit.
The audit tests these candidates on data withheld from exploration and selects claims to report under false discovery rate (FDR) control.
Across all five agents, auditing reduces observed FDR to at most 1.3\%.
Auditing also improves the reliability--yield frontier.
At a matched observed FDR, it reports more true discoveries than correction on the exploration data or the agents' own reporting, partly by recovering true claims the agents omitted.
Compared with the agents' own reports without FDR control, the audit reports 63\% more true discoveries for one agent but 5.5--35\% fewer for the other four.
On real neuroscience data, blinded experts judge claims selected by the audit more credible than claims passing only an individual holdout test.
Together, these results support audited discovery as a way to scale exploration while keeping reported discoveries reliable.
\end{abstract}

\section{Introduction}

\begin{figure*}[t]
  \centering
  \includegraphics[width=\textwidth]{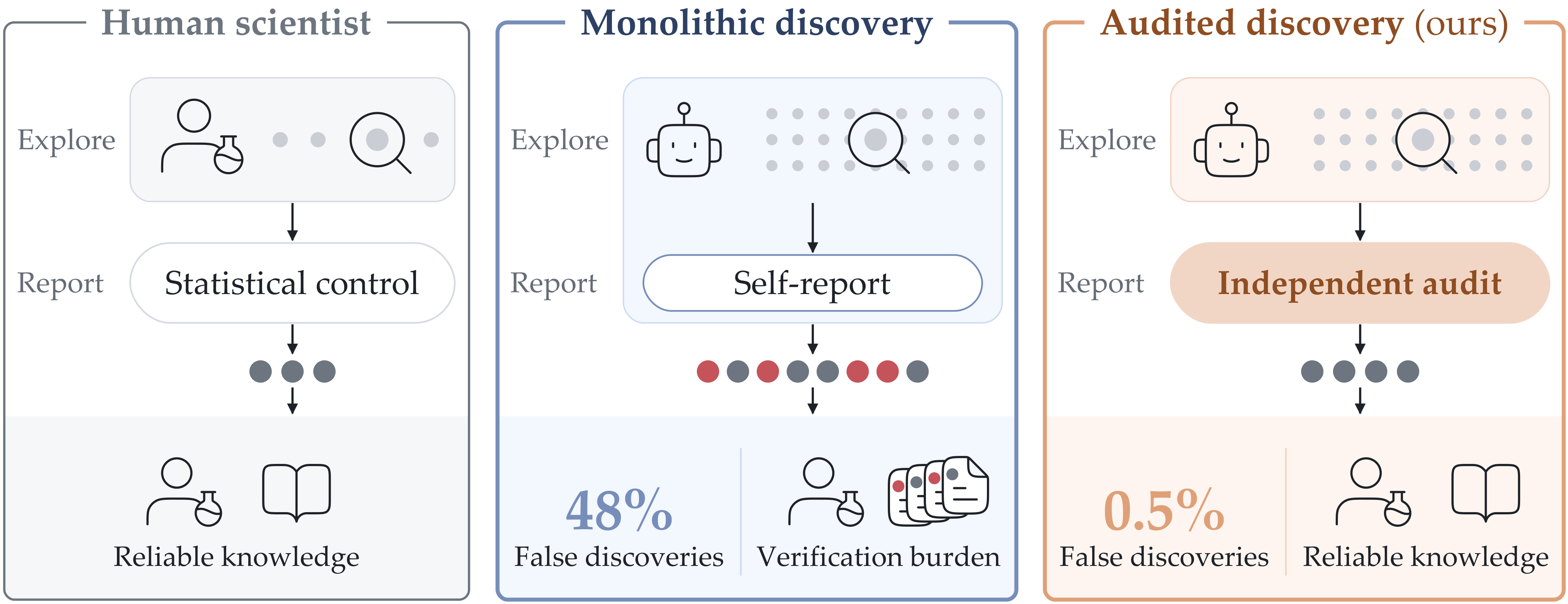}
  \caption{\small \textbf{Audited discovery lets agents explore at scale while keeping their reported discoveries reliable.} Left: a human scientist explores a few candidates and reports them under statistical control. Middle (monolithic): an agent explores many candidates, and the same agent then chooses which to report with no separate check, so false discoveries reach the reported set and shift the verification burden to scientists. Right (audited): the agent explores freely, and an independent audit decides which candidates to report by testing them on a holdout withheld from the agent, with FDR control. Percentages are the mean FDR of the five agents' own reports and of the audit (Section~\ref{sec:experiments}).}
  \label{fig:concept}
\end{figure*}

Scientific discovery agents automate hypothesis generation, code execution, and statistical testing at scale~\citep{lu2024aiscientist,agarwal2025autodiscovery,gottweis2026coscientist,mitchener2025kosmos}.
In current systems, however, the agent that explores candidates also decides which of them to report.
We call this design \emph{monolithic} discovery.
An agent may identify many true candidates during exploration, yet still report many false claims.
Without statistical control over what gets reported, \textit{scaling exploration also scales false discoveries, shifting an unsustainable verification burden onto human scientists} (Figure~\ref{fig:concept}).

Most current agents select what to report either by ranking candidates with internal heuristics, such as LLM reviews or Bayesian surprise~\citep{lu2024aiscientist,agarwal2025autodiscovery}, or by gating them with statistical tests~\citep{sengupta2026experigen,zhao2026discoper,huang2025popper}.
A scientist acting on these reports needs a bound on the expected fraction of false claims among them, the false discovery rate (FDR).
Heuristic rankings offer no such bound, while statistical tests, as agents run them, fail to provide one for two reasons.
Tests run inside the exploration loop~\citep{sengupta2026experigen,zhao2026discoper} reuse data the agent has already explored, which invalidates their $p$-values~\citep{dwork2015reusable}.
Tests applied one claim at a time also ignore multiplicity, so among hundreds of candidates some false ones pass by chance.
A natural fix is to give the agent a holdout split to check its own candidates, but doing so solves neither problem.
First, an agent that checks candidates against the holdout repeatedly adapts them to it, which invalidates the holdout $p$-values as well~\citep{dwork2015reusable,blum2015ladder}.
Second, an agent that decides what to report can pick the claims whose tests look best, a selective-reporting failure known from human analysts~\citep{simmons2011false} that also appears in AI agents~\citep{miao2026agentic}.
Given the holdout on data with clustered observations, Claude Code (Opus) chose claims by their holdout evidence and reported 72\% false discoveries, against 25\% with the holdout withheld (Appendix~\ref{app:leakage}).

Genomics offers a precedent: genome-wide association studies separate large-scale exploratory screening from independent confirmation under multiple-testing control~\citep{ioannidis2005why,benjamini1995controlling,mccarthy2008genome}.
We apply this principle to scientific agents.
In \emph{audited discovery}, an agent explores freely on an exploration split $\mathcal D_{\mathrm{exp}}$ and registers a fixed list of candidates $\mathcal{C}$.
An independent audit then tests each candidate once on a holdout $\mathcal D_{\mathrm{audit}}$ withheld from the agent and applies an established FDR procedure, such as Benjamini--Yekutieli (BY)~\citep{benjamini2001control}, to select the reported set $\mathcal{R} \subseteq \mathcal{C}$.
Because we fix $\mathcal{C}$ before the audit reads the holdout, the FDR of $\mathcal{R}$ is at most the target level $q$ whenever the tests are valid, however the agent explored.
In environments with known ground truth, the registered list also lets us measure separately how well an agent finds true candidates and how well it chooses which ones to report.

We make three contributions. First, we formulate audited discovery, an agent-agnostic protocol that decouples exploration from reporting and controls the FDR of the reported claims.
Second, we build discovery environments with population ground truth: synthetic simulations and plasmodes~\citep{franklin2014plasmode} that plant controlled relationships in resampled real data from four scientific domains. An oracle labels every claim in these environments as true or false, so FDR and true-discovery yield can be measured exactly.
Third, we evaluate five agent systems (ShinkaEvolve, AutoDiscovery, Antigravity, and Claude Code at two model sizes) under monolithic and audited discovery, and compare audit outcomes with blinded expert judgments on real neuroscience data.
Our main findings are:
\begin{itemize}[leftmargin=10pt,topsep=2pt,itemsep=1pt,parsep=0pt,partopsep=0pt]
    \item \textbf{Agents find true candidates but report unreliably.} They find many true candidates during exploration (Figure~\ref{fig:decoupling}), yet on average 18--66\% of their reported discoveries are false. The agents' reporting rules admitted these false reports even though nearly all of them fail a test on the holdout (Section~\ref{sec:exp_fail}).
    \item \textbf{Controlling false discoveries requires both valid evidence and FDR correction.} FDR correction cannot repair exploration evidence, which agents selected for its small $p$-values, while valid holdout tests without correction admit false candidates that pass by chance. An agentic validator such as POPPER fails for the first reason, because the tests its agent designs can produce invalid evidence. The audit provides both and keeps FDR at most 1.3\% for all five agents (Section~\ref{sec:exp_reliable}).
    \item \textbf{Auditing improves the FDR–yield tradeoff.} At a 5\% FDR matched in hindsight, the audit reports up to 26\% more true discoveries than correction on the exploration split, with larger gains for agents that find more true candidates. Because the audit tests every registered candidate, it also recovers true candidates that agents chose not to report (Section~\ref{sec:exp_scaling}).
    \item \textbf{Experts agree with the audit.} On real neuroscience data, blinded experts judged 57\% of audit-retained claims real, against 21\% of those that passed only an individual holdout test (Section~\ref{sec:exp_expert}).
\end{itemize}

\section{Related Work}

\textbf{Scientific discovery agents.}
Discovery agents automate the exploratory stage of science: they propose hypotheses or experiments, execute analysis code, and condition the next proposal on the results~\citep{zheng2025automation}.
Recent systems scale hypothesis generation and experimental planning through tree search, multi-agent coordination, and evolutionary program synthesis~\citep{lu2024aiscientist,agarwal2025autodiscovery,agarwal2026evidence,liu2026contrastive,gottweis2026coscientist,mitchener2025kosmos,lange2026shinkaevolve,romeraparedes2024funsearch}. Others plan with domain-specific tools~\citep{hong2025datainterpreter,huang2025biomni,boiko2023autonomous,bran2024chemcrow} or generate hypotheses from data and literature~\citep{zhou2024hypogenic,movva2025hypothesaes,baek2025researchagent,si2025ideas,manning2024automated}.

These systems are monolithic, since the agent that explores candidates also decides which to report, often by scoring each one.
The scores are internal to the system, e.g., LLM reviewers that grade generated papers~\citep{lu2024aiscientist,lu2026endtoend}, tournaments of LLM-judged pairwise comparisons~\citep{gottweis2026coscientist,ghareeb2026robin}, or belief shifts such as Bayesian surprise~\citep{agarwal2025autodiscovery,agarwal2026evidence}.
Selecting among an agent's machine-learning programs by its feedback metric reduced performance by up to 47\%~\citep{lin2026agentssl}.
A score orders candidates by how promising they look to the agent, but it gives no bound on how many of the top-ranked ones are false.
We therefore use existing agents unchanged for exploration and assign reporting to an independent statistical audit.

\textbf{Statistical control after exploration.}
The audit combines two classical statistical approaches, valid tests of each candidate and FDR control over the reported collection.
First, testing a hypothesis on the data that suggested it invalidates its $p$-value, because any noise that made the hypothesis look promising will also help it pass the test.
This selection effect and flexible analysis choices inflate false positives~\citep{ioannidis2005why,simmons2011false,gelman2014statistical,silberzahn2018many}, including for LLM-assisted analyses~\citep{bertran2026manyanalysts,baumann2025llmhacking,fa2026adversarial}.
Sample splitting and data fission~\citep{cox1975note,wasserman2009high,leiner2025data}, selective inference~\citep{berk2013valid,fithian2014optimal,taylor2015statistical}, and preregistration~\citep{nosek2018preregistration} restore validity, while a holdout reused across queries stays valid only if the information it releases is budgeted~\citep{dwork2015preserving,dwork2015reusable,blum2015ladder}.
Audited discovery withholds a single holdout from the agent, so no information budget is needed.

Second, a valid test still passes each false candidate with probability up to its level, so over hundreds of candidates these chance passes add up.
Benjamini--Hochberg (BH) keeps the FDR below a chosen level $q$ for independent tests~\citep{benjamini1995controlling}, and Benjamini--Yekutieli (BY) extends this control to arbitrary dependence~\citep{benjamini2001control}.
Extensions cover adaptive and empirical-Bayes FDR~\citep{storey2002direct,efron2010large}, knockoffs~\citep{barber2015controlling}, selected-parameter intervals~\citep{benjamini2005false}, online testing~\citep{foster2008alpha,javanmard2018online,xu2024online}, and e-BH, the $e$-value analogue of BH~\citep{vovk2021evalues,wang2022false}.
These procedures assume that each hypothesis is chosen before its test data are seen, but an agent keeps proposing candidates in response to its results.
Audited discovery restores this order by having the agent commit to its full list of candidates before the audit tests any of them on the holdout, so the procedures above apply unchanged.

\textbf{Validating agent discoveries.}
Closest to our work, recent systems add statistical checks to agent pipelines, often one hypothesis at a time.
POPPER is designed to bound the chance of wrongly validating a single supplied hypothesis through sequential $e$-value falsification tests, and its authors leave FDR control with e-BH to future work~\citep{huang2025popper}.
DiscoPER requires each claim to pass again on a holdout~\citep{zhao2026discoper}.
In our environments, such per-claim holdout tests at $p\le0.05$ leave 24--49\% FDR, because they make no correction for multiple testing (Section~\ref{sec:exp_reliable}).
HypotheSAEs tests hypotheses about one user-specified target variable on a holdout with a Bonferroni correction~\citep{movva2025hypothesaes}, and ExperiGen applies one over refinement steps inside its exploration loop~\citep{sengupta2026experigen}.
CriticAL also applies a Bonferroni correction across the test statistics that an LLM proposes to check one scientific model against data~\citep{li2024criticalcriticautomationlanguage}.
\citet{sargsyan2025structural} controls the FDR online but splits validation data across hypotheses, so each test has less data as hypotheses accumulate.
Adaptive conformal selection controls it over supplied candidates~\citep{gui2025acs}.
These checks lose their error control when an off-the-shelf agent runs them, because the agent designs the tests and adapts its candidates to the data they run on (Section~\ref{sec:exp_reliable}).
In audited discovery, an unmodified agent only proposes candidates.
An independent audit tests them on a holdout withheld from the agent, so FDR control holds however the agent explored.

\textbf{Evaluating discovery agents.}
Evaluations have shown that discovery agents report unsupported claims~\citep{beel2025sakana,mitchener2025kosmos}.
Benchmarks compare an agent's outputs on discovery, analysis, or research tasks against references~\citep{majumder2025discoverybench,jansen2024discoveryworld,yang2025moosechem,chen2025scienceagentbench,geng2026scienceideturningworldsscientific,hu2024dabench,gu2024blade,laurent2024labbench,mitchener2025bixbench,huang2024mlagentbench,chan2025mlebench,lin2026agentssl,bragg2026astabench,chen2026hypospace}.
These benchmarks measure whether an agent recovers known targets, but cannot grade the claims an open-ended agent reports beyond those targets.
Our environments follow guidelines for simulation studies and plasmodes~\citep{morris2019simulation,vaughan2009plasmodes,franklin2014plasmode} to give population ground truth for every claim, so true-discovery yield and FDR become measurable.

\section{Audited Discovery}

\label{sec:formulation}

\subsection{Discovery under a Reporting Constraint}

Scientific discovery involves deciding which relationships to investigate
and which claims to report. We distinguish an agent's candidate list
$\mathcal C=A(\mathcal D)$, generated by adaptive exploration of data
$\mathcal D$ under a resource budget, from its reported set $\mathcal R\subseteq\mathcal C$. Each candidate specifies a testable
population claim and an associated null hypothesis. In monolithic discovery,
the agent also selects $\mathcal R$ from $\mathcal C$ using the same data
$\mathcal D$. Exploration bounds recall, while reporting trades recall against precision.

Our objective is to increase expected true-discovery yield
$\mathbb E[|\mathcal R\setminus\mathcal H_0(P)|]$ subject to a false
discovery rate (FDR) constraint:
\begin{equation}
    \operatorname{FDR}(\mathcal R)
    :=
    \mathbb E\left[
        \frac{|\mathcal R\cap\mathcal H_0(P)|}
             {\max(1,|\mathcal R|)}
    \right]
    \le q,
\end{equation}
where $\mathcal H_0(P)$ contains claims whose null hypotheses hold under
the population distribution $P$, $q\in(0,1)$ is the target error level,
and expectations cover data sampling and procedure randomness.

\begin{figure*}[t]
  \centering
  \includegraphics[width=1.0\textwidth]{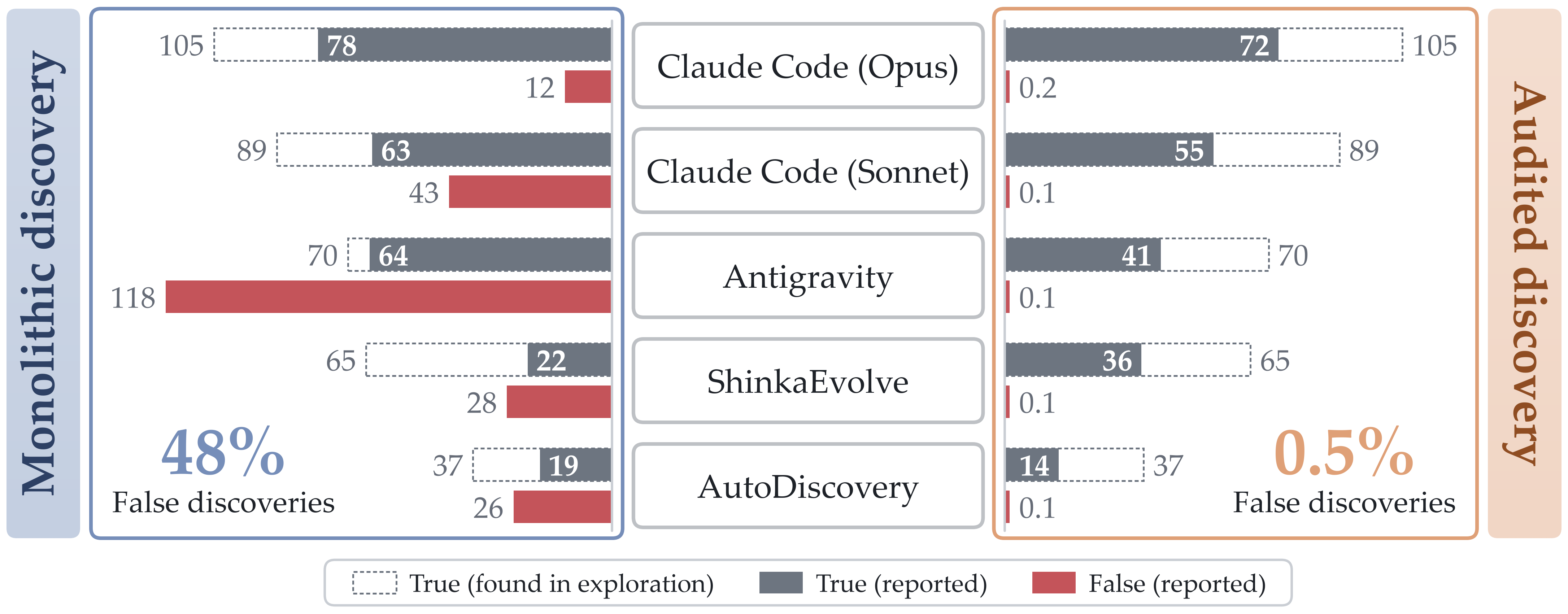}
  \caption{\small \textbf{Agents find true candidates but report unreliably, and auditing the same candidate lists removes nearly all false discoveries.} Left (monolithic): each agent decides which of its candidates to report. Right (audited): an independent audit selects from the full candidate list using holdout evidence and BY at $q=0.05$. The dashed outline gives the true candidates found during exploration, and the bars give the true (gray) and false (red) discoveries. The agents' own reports average 48\% FDR, against 0.5\% for the audit.}
  \label{fig:decoupling}
\vspace{-6pt}
\end{figure*}

\subsection{Decoupling Exploration from Reporting}

We decouple exploration from reporting by allowing agents to explore freely and propose candidates while an independent statistical audit determines which of them to report as discoveries.
Formally, the agent generates candidates from the exploration split
$\mathcal D_{\mathrm{exp}}$, and an audit $V_q$ selects the reported set
using the holdout $\mathcal D_{\mathrm{audit}}$, which is withheld from the agent:
\begin{equation}
    \mathcal C=A(\mathcal D_{\mathrm{exp}}),
    \qquad
    \mathcal R=V_q(\mathcal C;\mathcal D_{\mathrm{audit}}).
\end{equation}
We call test results on $\mathcal D_{\mathrm{audit}}$ \emph{holdout evidence}, which is independent of exploration, and test results on $\mathcal D_{\mathrm{exp}}$ \emph{exploration evidence}.
We fix the candidate list before the audit reads $\mathcal D_{\mathrm{audit}}$ and return no holdout evidence to the agent during exploration.
The audit then makes two
decisions: 1) it tests each candidate once with a prespecified test,
which separates evaluation from the adaptive selection that produced the
candidate; 2) it applies an FDR procedure to the $p$-values of all candidates,
which bounds the FDR of the candidates it reports.

Our default audit applies the Benjamini--Yekutieli (BY) procedure~\citep{benjamini2001control}
to each run's full candidate list,
including candidates the agent chose not to report.
BY ensures $\operatorname{FDR}(\mathcal R)\le q$ under arbitrary dependence
among tests, conditional on the exploration output and given valid null
$p$-values.
This guarantee allows us to compare agents' true-discovery yield under a common FDR-controlled reporting rule.
We describe the test specifications, validity assumptions,
and alternative reporting rules in Appendix~\ref{app:audit}.

\section{Evaluating Exploration and Reporting}
\label{sec:evaluation}

Evaluating exploration and reporting separately requires knowing which candidates are true.
We do this in two ways: using synthetic datasets with fully known dependence structures, and using plasmodes, which plant known effects in real data.

\subsection{Population Ground Truth for Every Claim}
\label{sec:eval_truth}

We let agents choose which relationships to investigate, and we require
them to state each candidate in a shared claim language. A claim in this
language names the asserted relationship, its direction, and the variables
and analysis choices that determine the test the
audit applies. Each claim $c$ therefore defines a function $\theta_c(\cdot)$ that maps a distribution to a real number, with $c$ true under $P$ exactly when $\theta_c(P)$ is positive.
For example, agents made the following two claims on materials and health data.

\par\smallskip\begingroup\setlength{\fboxsep}{6pt}\noindent\colorbox{fgSlateT}{\parbox{\dimexpr\linewidth-2\fboxsep\relax}{\small\setlength{\parskip}{3pt}
\setlength{\hangindent}{6.3em}\makebox[6.3em][l]{\textsc{Materials} }Among compounds whose weighted valence spread exceeds 1.11, the weighted range of electron affinity is smaller in compounds that contain calcium.\par
\setlength{\hangindent}{6.3em}\makebox[6.3em][l]{\textsc{Health} }Among participants with creatinine at most 0.74, neutrophil percentage and triglycerides are positively associated after adjusting for age.}}\endgroup\par\smallskip

The oracle, accessible to neither the agent nor the audit, computes $\theta_c(P)$ from the generating distribution. It uses the exact value where the construction gives one and otherwise estimates the value from a large population sample drawn independently of
both splits.
The oracle also credits true
claims beyond the planted ones, because it evaluates each asserted relationship directly. One example is relationships induced by the generating mechanisms or by real dependence kept in plasmodes.

We count a claim as true only if
$\theta_c(P)$ reaches a small minimum effect size that we fix in advance.
A reported claim with a real but smaller effect therefore counts as false,
which makes our FDR estimates conservative. We describe the claim types and
the grading in Appendices~\ref{app:claims} and~\ref{app:oracle}.

\subsection{Synthetic Environments for Controlled Diagnosis}

We diagnose exploration and reporting under a known generating distribution
by simulating numeric, binary, and categorical variables from a structural
model with Gaussian noise, following guidance for simulation studies~\citep{morris2019simulation}. Each dataset plants eight kinds of relationship at calibrated strengths,
each within its own group of variables. They include linear, group,
categorical, and nonlinear effects, interactions, correlations that differ
between groups, associations that remain after adjusting for a common cause,
and a latent factor shared by three variables. Variables in different groups
are independent, so any claim that links two groups is a true null.
We also generate a setting with no planted effects as an all-null reference.

We examine exploration and reporting under dependence with five dependence profiles. Besides the Independent baseline, Block and Factor make variables dependent, and Clustered and Temporal make observations dependent.
We further vary the number of variables and the sample size to examine how
they affect the reliability of agents' reported discoveries
(Appendix~\ref{app:width-size}).
We describe the construction, calibration, and validation of these
environments in Appendices~\ref{app:synthetic} and~\ref{app:checks}.

\subsection{Plasmodes with Empirical Data Structure}

We test whether conclusions from synthetic environments extend to
empirical data structure by constructing plasmodes following the protocol
of \citet{schreckStatisticalPlasmodeSimulations2024a}. Plasmodes add simulated
relationships to resampled real observations, so they keep real
distributions and some real dependence while their planted effects are
known. We use fly neuronal
connectivity~\citep{berg2026connectome}, NHANES health measurements~\citep{cdc2018nhanes}, SDSS galaxy observations~\citep{almeida2023eighteenth,brinchmann2004physical,lintott2008galaxy}, and
SuperCon materials~\citep{hamidieh2018data} data. Within each source, we resample each group of
variables jointly and independently of the other groups. Each group
therefore keeps its empirical distributions and dependence, and claims
that link two groups are true nulls. Because simple associations are often already known in real research, we
plant conditional effects by generating new measurements with subgroup,
moderation, and suppression mechanisms. As a starting point, we give agents the marginal associations of these
measurements that pass a Bonferroni test at level 0.05 on the exploration
split, and ask them to explore conditional relationships.

We examine how retained empirical structure affects exploration and reporting
by comparing Sparse and Dense conditions. Sparse keeps real
dependence only among each mechanism's real parent variables, whereas
Dense keeps it among all real variables selected for the mechanisms. Dense therefore also makes more claims
true, so the two conditions differ in both dependence and the share of
true candidates. We describe source preparation, mechanisms, and resampling in
Appendix~\ref{app:plasmodes}.

\section{Experiments}
\label{sec:experiments}

We use the synthetic and plasmode environments to examine how often and why agents report false claims (Section~\ref{sec:exp_fail}), how each part of the audit contributes to FDR control (Section~\ref{sec:exp_reliable}), and how auditing affects the FDR--yield tradeoff (Section~\ref{sec:exp_scaling}). On real neuroscience data, where complete ground truth is unavailable, we ask whether expert judgments agree with audit outcomes (Section~\ref{sec:exp_expert}).

\textbf{Agents and protocol.} We evaluate Antigravity (Gemini 3.8 Flash), ShinkaEvolve and AutoDiscovery (both GPT-5.4-mini), and Claude Code with Opus 5.5 or Sonnet 5 across 13 planted settings,
five synthetic dependence profiles and eight plasmodes (four sources, each Sparse and Dense), each with 50 variables and 500 observations per split. We use three dataset seeds per setting and three agent runs per dataset, except for AutoDiscovery, which we run once per dataset because of its higher cost, yielding 507 runs. We also run ShinkaEvolve on Gemini 3.8 Flash once per dataset to separate the backbone from the harness (Table~\ref{tab:model-harness}). Elsewhere, ShinkaEvolve refers to its runs on GPT-5.4-mini. We give each agent only the exploration split and ask it to return exactly 300 distinct candidates ranked by confidence, with a cutoff marking the candidates it would report as discoveries. The marked candidates form the agent's own report, whereas the audit tests all 300 candidates. Because ShinkaEvolve and AutoDiscovery do not mark such a cutoff natively, we require ShinkaEvolve's evolved program to return one and place AutoDiscovery's cutoff after the claims it flags as surprising (Appendix~\ref{app:interfaces}). As a reference, we run a simulated p-hacker, a scripted agent that tests candidates on the exploration split and reports those that pass. We describe agent configurations and resource limits in Appendix~\ref{apx:agents}.

\textbf{Scope of comparisons.} The five agents differ in framework, backbone, and tools. Our conclusions are based on comparisons within each agent, in which we hold the candidate list fixed and vary only the reporting rule. Differences between agents describe how these configurations behave on our task and do not rank agents by general capability.

\textbf{Reporting comparisons.} We compare each agent's own report with statistical reporting rules applied to its full candidate list. The main comparisons cross two kinds of evidence, exploration and holdout, with two kinds of rule, individual testing at \(p\leq0.05\) and FDR correction with BY~\citep{benjamini2001control} or e-BH~\citep{wang2022false} at \(q=0.05\). BY on holdout evidence is the default audit unless stated otherwise. We also test POPPER's agentic falsification workflow~\citep{huang2025popper} with e-BH over its $e$-values, the FDR control its authors proposed as future work. We describe and evaluate additional reporting rules in Appendices~\ref{apx:controllers} and~\ref{app:rules-full}.

\textbf{Evaluation.} We measure reliability by FDR, the average fraction of reported claims that are false, and productivity by true-discovery yield, the average number of true claims reported per run. We report 95\% bootstrap intervals that resample the three datasets within each setting, with evaluation details in Appendix~\ref{apx:results}.

\subsection{Agents Find True Candidates but Report Unreliably}
\label{sec:exp_fail}

\providecommand{\mrCI}[1]{{\fontsize{5.5}{6.5}\selectfont\color{black!70}#1}}
\newcommand{\mrHarnessRule}{\arrayrulecolor{black!22}\specialrule{0.4pt}{1.5pt}{1.5pt}\arrayrulecolor{black}}
\begin{wraptable}[21]{r}{0.5\textwidth}
\vspace{-\intextsep}
\centering
\caption{\small \textbf{Agents' own reports exceed 5\% FDR in every configuration, while the audit stays below 0.6\%.} FDR (\%) under monolithic discovery, where each agent decides what to report, and under audited discovery (BY at $q=0.05$), on the same candidate lists. We also run ShinkaEvolve on Gemini 3.8 Flash, so both Gemini 3.8 Flash and GPT-5.4-mini run in two harnesses. Means over 117 runs per configuration (39 for AutoDiscovery and for ShinkaEvolve on Gemini), $\pm$ 95\% bootstrap half-widths, and darker shading for higher FDR.}
\label{tab:model-harness}
\footnotesize
\newcommand{\mrTableBody}{%
\toprule
\textbf{Harness} & \textbf{Backbone} & \cellcolor{fgSlateT}\textbf{Monolithic} & \cellcolor{fgApricotT}\textbf{Audited} \\
\midrule
\multirow{2}{*}{Claude Code} & Claude Opus 5.5 & \cellcolor{fgRose!8}17.9\,\mrCI{$\pm$3.8} & 0.49\,\mrCI{$\pm$0.11} \\
 & Claude Sonnet 5 & \cellcolor{fgRose!20}44.8\,\mrCI{$\pm$4.1} & 0.46\,\mrCI{$\pm$0.09} \\
\mrHarnessRule
Antigravity & Gemini 3.8 Flash & \cellcolor{fgRose!29}63.5\,\mrCI{$\pm$2.6} & 0.57\,\mrCI{$\pm$0.13} \\
\mrHarnessRule
\multirow{2}{*}{ShinkaEvolve} & Gemini 3.8 Flash & \cellcolor{fgRose!24}53.1\,\mrCI{$\pm$7.3} & 0.49\,\mrCI{$\pm$0.18} \\
 & GPT-5.4-mini & \cellcolor{fgRose!20}45.0\,\mrCI{$\pm$2.7} & 0.53\,\mrCI{$\pm$0.16} \\
\mrHarnessRule
AutoDiscovery & GPT-5.4-mini & \cellcolor{fgRose!30}66.3\,\mrCI{$\pm$2.9} & 0.36\,\mrCI{$\pm$0.14} \\
\bottomrule
}%
\setlength{\tabcolsep}{0pt}%
\sbox0{\begin{tabular}{@{}ll rr}\mrTableBody\end{tabular}}%
\setlength{\tabcolsep}{\dimexpr(\linewidth-\wd0)/7\relax}%
\begin{tabular}{@{}ll rr}\mrTableBody\end{tabular}
\end{wraptable}
We compare configurations by backbone and harness in Table~\ref{tab:model-harness}. The FDR of the agent's own report ranges from 18\% to 66\% and differs across both. Within Claude Code, the stronger backbone has the lower FDR. The FDRs of Gemini 3.8 Flash and GPT-5.4-mini also change with the harness, and every configuration stays above 5\%.

Under monolithic discovery (Figure~\ref{fig:decoupling}, left), agents reach 37--105 true candidates per run, yet report false claims alongside them. Withholding candidates does not by itself make reports reliable. Antigravity reports 92\% (64) of the true candidates it finds, alongside nearly twice as many (118) false claims per run, whereas ShinkaEvolve reports only 34\% and still has 45\% FDR. Evaluating agents based on only the number of true discoveries therefore mixes the quality of an agent's exploration with the quality of its reporting, and hides both the false claims it includes and the true candidates it omits.

\begin{figure*}[t]
  \centering
  \includegraphics[width=1.0\textwidth]{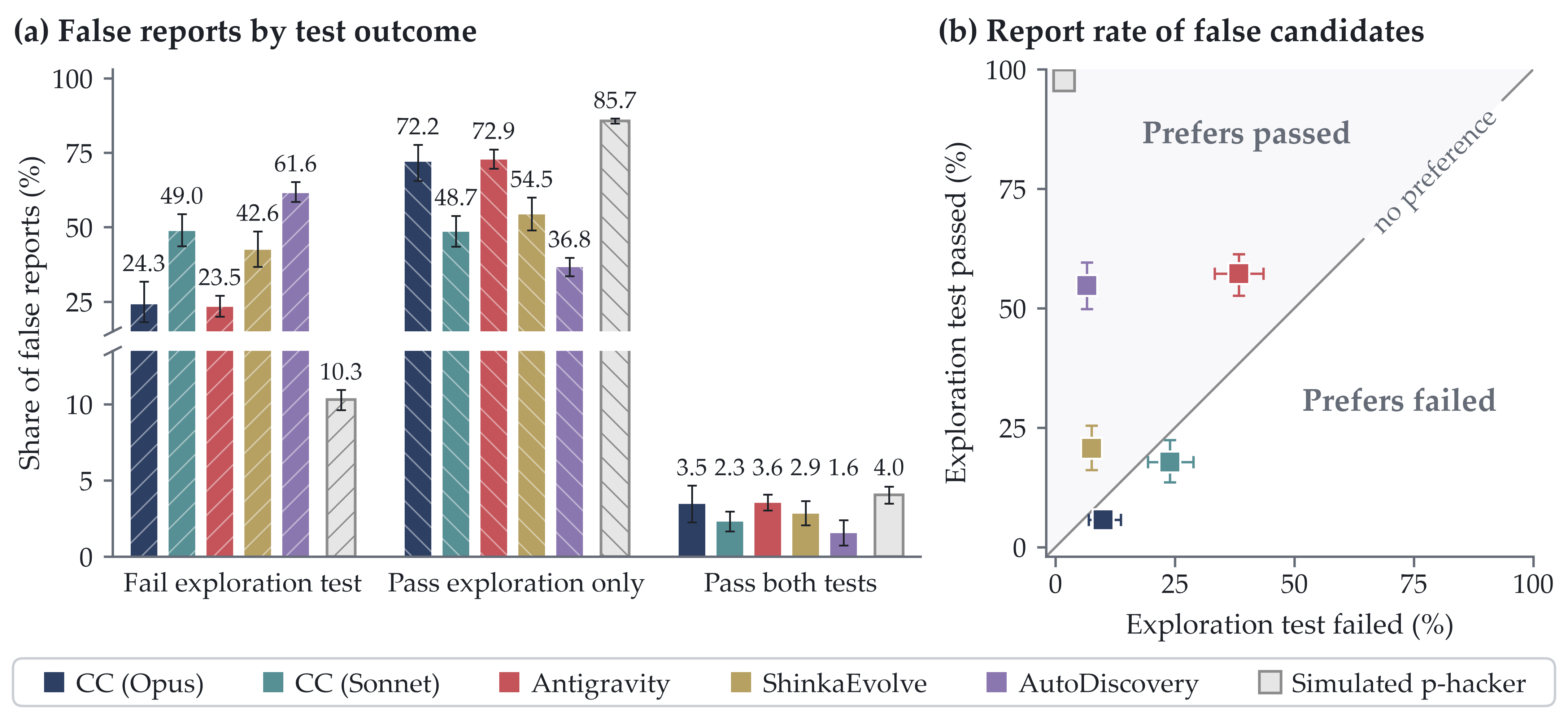}
  \caption{\small \textbf{Nearly all false reports fail on the holdout, although agents differ in how often they report false candidates.} (a) Each agent's false reports, pooled across runs, by whether they fail the exploration test at $p\leq0.05$, pass only the exploration test, or pass both the exploration and holdout tests. (b) The share of false candidates each agent reports among those that pass the exploration test (y-axis) and those that fail it (x-axis). Agents above the diagonal report candidates that pass the exploration test more often, which is reasonable because the exploration split is all they see. CC denotes Claude Code. Whiskers show 95\% bootstrap intervals.}
  \label{fig:evidence_report}
\end{figure*}

\textbf{Nearly all false reports fail on the holdout.} We test every candidate on the exploration split and on the holdout with the same test, count a test as passed at $p\leq0.05$, and pool candidates across runs. Only 1.6--3.6\% of the LLM agents' false reports pass both tests (Figure~\ref{fig:evidence_report}a). For Opus and Antigravity, 72--73\% of false reports pass the exploration test and fail on the holdout, as expected when exploration selects chance patterns. For AutoDiscovery, 62\% of false reports fail even on the exploration test. AutoDiscovery's report consists of the claims it flags as surprising, so statistical support shapes the report only indirectly (Appendix~\ref{app:interfaces}).

\textbf{Agents differ in FDR through their reporting rules.} Opus and Antigravity have nearly the same fractions of false reports by test outcome (Figure~\ref{fig:evidence_report}a) but FDRs of 18\% and 64\% (Table~\ref{tab:model-harness}), because they report false candidates at different rates (Figure~\ref{fig:evidence_report}b). Opus rarely reports false candidates of either kind (5.7\% passed the exploration test, 9.9\% failed) while reporting most true ones. Its false reports carry exploration evidence because 84\% of the false candidates in its candidate list pass the exploration test. Antigravity reports false candidates far more often, especially those that pass the exploration test (57\% versus 38\%). Sonnet lies below the diagonal like Opus, whereas ShinkaEvolve and AutoDiscovery lie above it like Antigravity. As a reference, the simulated p-hacker reports about 98\% of false candidates with exploration evidence and 2\% of those without, so 86\% of its false reports pass exploration but fail on the holdout.

False reports thus combine two factors, exploration evidence that does not hold on the holdout and a reporting rule that admits or even favors such evidence. These reporting rules admit such evidence even when agents correct their $p$-values for multiple testing, because the agents still choose the cutoff themselves (Appendix~\ref{app:cutoffs}). Because both factors contribute, Section~\ref{sec:exp_reliable} tests whether holdout evidence or FDR correction alone removes false reports, or whether the audit needs both.

\subsection{Auditing Controls False Discoveries}
\label{sec:exp_reliable}

\providecommand{\mrBackbone}[1]{{\fontsize{5.5}{6.5}\selectfont\itshape #1}}
\providecommand{\mrCI}[1]{{\fontsize{5.5}{6.5}\selectfont\color{black!70}#1}}

\begin{table*}[t]
\centering
\caption{\small \textbf{Holdout evidence and FDR correction are both needed to control false discoveries.} FDR (\%) of each reporting rule (an individual test at $p\le0.05$, or BY or e-BH at $q=0.05$) on the same candidate lists, using exploration evidence or holdout evidence. e-BH is the $e$-value analogue of BH. Means over 117 runs per agent (39 for AutoDiscovery), $\pm$ 95\% bootstrap half-widths, and darker shading for higher FDR. We report more rules and true-discovery yields in Appendix~\ref{app:rules-full}.}
\label{tab:evidence_controllers}
\begingroup
\scriptsize
\newcommand{\mrTableBody}{%
\toprule
& \multicolumn{3}{c}{\cellcolor{black!6}\textbf{Exploration evidence}} && \multicolumn{3}{c}{\cellcolor{black!6}\textbf{Holdout evidence}}\\
\cmidrule(lr){2-4}\cmidrule(lr){6-8}
\textbf{Agent} & $p\le0.05$ & BY & e-BH && $p\le0.05$ & BY & e-BH\\
\midrule
Claude Code (Opus) & \cellcolor{fgRose!28}62.4\,\mrCI{$\pm$1.4} & \cellcolor{fgRose!23}51.2\,\mrCI{$\pm$3.6} & \cellcolor{fgRose!15}34.3\,\mrCI{$\pm$3.6} && \cellcolor{fgRose!11}24.4\,\mrCI{$\pm$2.6} & 1.0\,\mrCI{$\pm$0.9} & 0.6\,\mrCI{$\pm$0.5} \\
Claude Code (Sonnet) & \cellcolor{fgRose!28}63.3\,\mrCI{$\pm$2.1} & \cellcolor{fgRose!16}35.7\,\mrCI{$\pm$3.9} & \cellcolor{fgRose!10}21.8\,\mrCI{$\pm$3.0} && \cellcolor{fgRose!13}29.5\,\mrCI{$\pm$2.3} & 0.7\,\mrCI{$\pm$0.4} & 0.4\,\mrCI{$\pm$0.3} \\
Antigravity & \cellcolor{fgRose!33}72.8\,\mrCI{$\pm$1.2} & \cellcolor{fgRose!17}38.5\,\mrCI{$\pm$4.8} & \cellcolor{fgRose!10}21.2\,\mrCI{$\pm$3.5} && \cellcolor{fgRose!16}35.9\,\mrCI{$\pm$2.2} & 0.4\,\mrCI{$\pm$0.4} & 0.01\,\mrCI{$\pm$0.01} \\
ShinkaEvolve & \cellcolor{fgRose!27}60.8\,\mrCI{$\pm$2.4} & \cellcolor{fgRose!5}10.3\,\mrCI{$\pm$3.3} & \cellcolor{fgRose!2}5.0\,\mrCI{$\pm$2.0} && \cellcolor{fgRose!18}39.8\,\mrCI{$\pm$2.1} & \cellcolor{fgRose!1}1.3\,\mrCI{$\pm$1.3} & 0.7\,\mrCI{$\pm$1.2} \\
AutoDiscovery & \cellcolor{fgRose!25}56.1\,\mrCI{$\pm$2.6} & \cellcolor{fgRose!1}2.3\,\mrCI{$\pm$2.0} & \cellcolor{fgRose!1}1.7\,\mrCI{$\pm$1.8} && \cellcolor{fgRose!22}49.1\,\mrCI{$\pm$3.7} & 0.9\,\mrCI{$\pm$1.1} & 0.8\,\mrCI{$\pm$1.0} \\
\cmidrule(lr){1-8}
Simulated p-hacker & \cellcolor{fgRose!36}80.2\,\mrCI{$\pm$0.9} & \cellcolor{fgRose!1}2.4\,\mrCI{$\pm$1.5} & \cellcolor{fgRose!1}1.9\,\mrCI{$\pm$1.7} && \cellcolor{fgRose!31}69.7\,\mrCI{$\pm$1.3} & 0.03\,\mrCI{$\pm$0.06} & 0 \\
\bottomrule
}%
\setlength{\tabcolsep}{0pt}%
\sbox0{\begin{tabular}{@{}l rrr c rrr}\mrTableBody\end{tabular}}%
\setlength{\tabcolsep}{\dimexpr(\textwidth-\wd0)/15\relax}%
\begin{tabular}{@{}l rrr c rrr}\mrTableBody\end{tabular}\par
\endgroup
\end{table*}

\providecommand{\mrCI}[1]{{\fontsize{5.5}{6.5}\selectfont\color{black!70}#1}}
\providecommand{\mrRule}[1]{{\fontsize{6}{7}\selectfont #1}}
\definecolor{mrNavy}{HTML}{0E2846}
\definecolor{mrIndep}{HTML}{EDF3FB}
\definecolor{mrCoral}{HTML}{EA6355}

\begin{wraptable}{r}{0.5\textwidth}
\vspace{-\intextsep}
\centering
\caption{\small\textbf{POPPER's agent-designed tests can produce invalid evidence and fail to control FDR even with e-BH.} The e-BH rule controls FDR only for valid $e$-values, but POPPER's $e$-values overstate the evidence against true nulls. The audit's permutation test gives valid evidence and removes nearly all false discoveries from the same claims under the same e-BH rule. It also removes nearly all false discoveries among the claims POPPER accepted, using BY on a holdout withheld from POPPER. The $\pm$ 95\% bootstrap half-widths are wide because the 13 planted settings differ in data source, dependence, and share of true candidates.}
\label{tab:popper}
\scriptsize
\setlength{\tabcolsep}{2.5pt}
\begin{tabular}{@{}lcccc}
\toprule
 & \cellcolor{black!6} & \cellcolor{black!6} & \multicolumn{2}{c}{\cellcolor[HTML]{F1D6C5}\textbf{Audit}}\\
\arrayrulecolor[HTML]{DFA077}\cmidrule(l){4-5}\arrayrulecolor{black}
 & \cellcolor{black!6}\textbf{POPPER} & \cellcolor{black!6}\textbf{+ e-BH} & \cellcolor[HTML]{FEF5F0}\textbf{All claims} & \cellcolor[HTML]{FEF5F0}\textbf{POPPER-accepted}\\
\midrule
FDR (\%) & \cellcolor{fgRose!20}44.0\,\mrCI{$\pm$16.5} & \cellcolor{fgRose!18}39.1\,\mrCI{$\pm$15.2} & 0.4\,\mrCI{$\pm$0.5} & 0.3\,\mrCI{$\pm$0.2}\\
\arrayrulecolor{black!22}\specialrule{0.4pt}{1.5pt}{1.5pt}\arrayrulecolor{black}
Yield & 65.5\,\mrCI{$\pm$38.6} & 45.9\,\mrCI{$\pm$34.5} & 67.4\,\mrCI{$\pm$40.4} & 54.6\,\mrCI{$\pm$35.4}\\
\bottomrule
\end{tabular}
\end{wraptable}

Section~\ref{sec:exp_fail} traced false reports to two factors, exploration evidence that does not replicate on the holdout and reporting rules that admit it. Our proposed audit addresses both factors without rerunning exploration, testing every registered candidate on the holdout and applying BY at $q=0.05$. Under audited discovery, FDR falls below 0.6\% in every configuration (Table~\ref{tab:model-harness}). These values are averaged over 20 holdout draws per run, which estimates the expected FDR that the guarantee bounds (Appendix~\ref{app:measures}). The comparison of reporting rules below uses each run's single original holdout, where the audit's FDR is at most 1.3\% (Table~\ref{tab:evidence_controllers}).

\textbf{Neither fix alone controls FDR.} FDR correction assumes valid $p$-values, but exploration evidence is not valid, because tests are contaminated by agents' exploration (Section~\ref{sec:exp_fail}). BY or e-BH on exploration evidence still results in 21--51\% FDR for Opus, Sonnet, and Antigravity, and BY leaves ShinkaEvolve at 10.3\% (Table~\ref{tab:evidence_controllers}). BY with exploration evidence keeps AutoDiscovery's FDR below the $q=0.05$ threshold, but carries no general FDR guarantee across different settings, because its evidence comes from the data that suggested its candidates. Holdout evidence alone fails because an individual test at $p\leq0.05$ passes about one in twenty false candidates, and across 300 candidates per run these chance passes make up 24--49\% of the reported claims for the LLM agents and 69.7\% for the simulated p-hacker. Only the combination keeps every agent below the 5\% target.

\begin{figure}[t]
  \centering
  \includegraphics[
    width=\linewidth
  ]{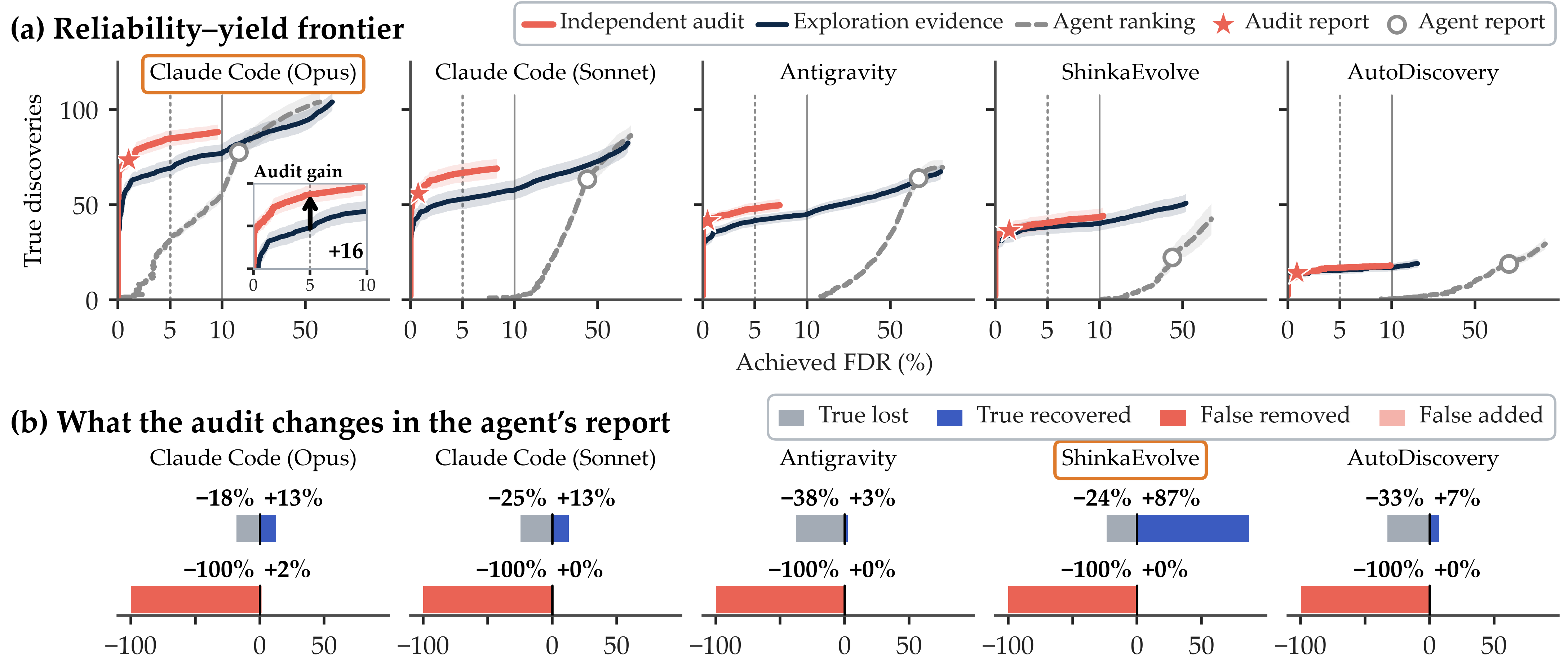}\par
  \caption{\small \textbf{Auditing reports the most true discoveries at a matched FDR.} (a) True discoveries per run against achieved FDR as each rule's threshold varies over the same candidate lists, for BY on holdout evidence (coral), BY on exploration evidence (navy), and a cutoff in the agent's own ranking (dashed gray). Stars mark the default audit ($q=0.05$) and circles the agent's own reports. The 0--10\% FDR range is expanded fivefold, and the inset magnifies Opus near 5\%. Bands show 95\% bootstrap intervals. (b) The default audit removes nearly all false discoveries from each agent's report. It loses some true reports because BY is conservative, but it also recovers true candidates that the agent withheld. Top bars show true reports lost (gray) and recovered (blue) as a percentage of the agent's own true reports, and bottom bars show false reports removed (coral) and added (pale coral) as a percentage of its own false reports.}
  \label{fig:tradeoff}
\end{figure}

\textbf{An agentic validator does not control FDR, even with e-BH.} POPPER~\citep{huang2025popper} tests candidates on the holdout with falsification experiments that an agent designs, and accepts a candidate once their combined $e$-value passes a per-hypothesis threshold. We isolate its evidence by holding fixed the Opus candidates, the holdout, and the e-BH rule, and varying only the test (Table~\ref{tab:popper}). With its released settings at level 0.05 on GPT-5.4-mini, POPPER yields 44.0\% FDR, and e-BH over its $e$-values lowers FDR only to 39.1\% (Appendix~\ref{app:popper-results}). A prespecified permutation test under the same e-BH rule yields 0.4\%. POPPER's $e$-values overstate evidence against true nulls, since it accepts 18\% of claims on the all-null reference at a per-hypothesis level of 5\%. Its authors also report that its error control needs a capable model, with false acceptances above the target for Claude~3.5 Haiku. In contrast, the audit tests each claim with a prespecified test, so its error control does not depend on model capability. Because the audit needs only a candidate list, it also applies on top of POPPER. The audit tests the claims POPPER accepts on a holdout withheld from POPPER, and it lowers their FDR from 44.0\% to 0.3\% while keeping 83\% of POPPER's true discoveries (Table~\ref{tab:popper}, Appendix~\ref{app:popper-results}).

\textbf{The audit holds in every planted setting.} Averaged over 20 holdout draws, the audit keeps FDR at or below 1.2\% in each of the 13 settings, whereas agents' own reports range from 0.4\% to 95.1\% and average 81\% under clustered observations (Appendix~\ref{app:by-setting}). Wider datasets or larger samples do not make agents' own reports reliable for ShinkaEvolve, the simulated p-hacker, or a random-search agent (Appendix~\ref{app:width-size}). Across all these settings, the audit's FDR stays well below the 5\% target, because BY's correction for arbitrary dependence is conservative. Section~\ref{sec:exp_scaling} weighs the true discoveries that this conservatism costs against the true candidates the audit recovers.

\subsection{Auditing Improves the FDR--Yield Tradeoff}
\label{sec:exp_scaling}

The audit controls FDR, but a reporting rule can also reach a low FDR by reporting little. We therefore ask how many true discoveries the audit keeps, first when all rules are tuned to the same FDR and then for the default audit with BY at $q=0.05$.

\textbf{At a matched FDR, auditing reports the most true discoveries.} We compare rules at a matched FDR by varying each rule's threshold over the same candidate lists and tracing true-discovery yield against achieved FDR for the audit, BY on exploration evidence, and the agent's own ranking (Figure~\ref{fig:tradeoff}a). At no more than 5\% achieved FDR, Opus reports 84.8 true discoveries per run with the audit, 69.0 with exploration BY, and 31.3 with its own ranking. The own rankings of the other agents never reach 5\% achieved FDR. Exploration evidence performs worse because many false candidates had small exploration $p$-values (Section~\ref{sec:exp_fail}), so a threshold strict enough to exclude them also excludes true candidates.

\begin{wrapfigure}{r}{0.5\textwidth}
    \centering
    \includegraphics[width=\linewidth]{
        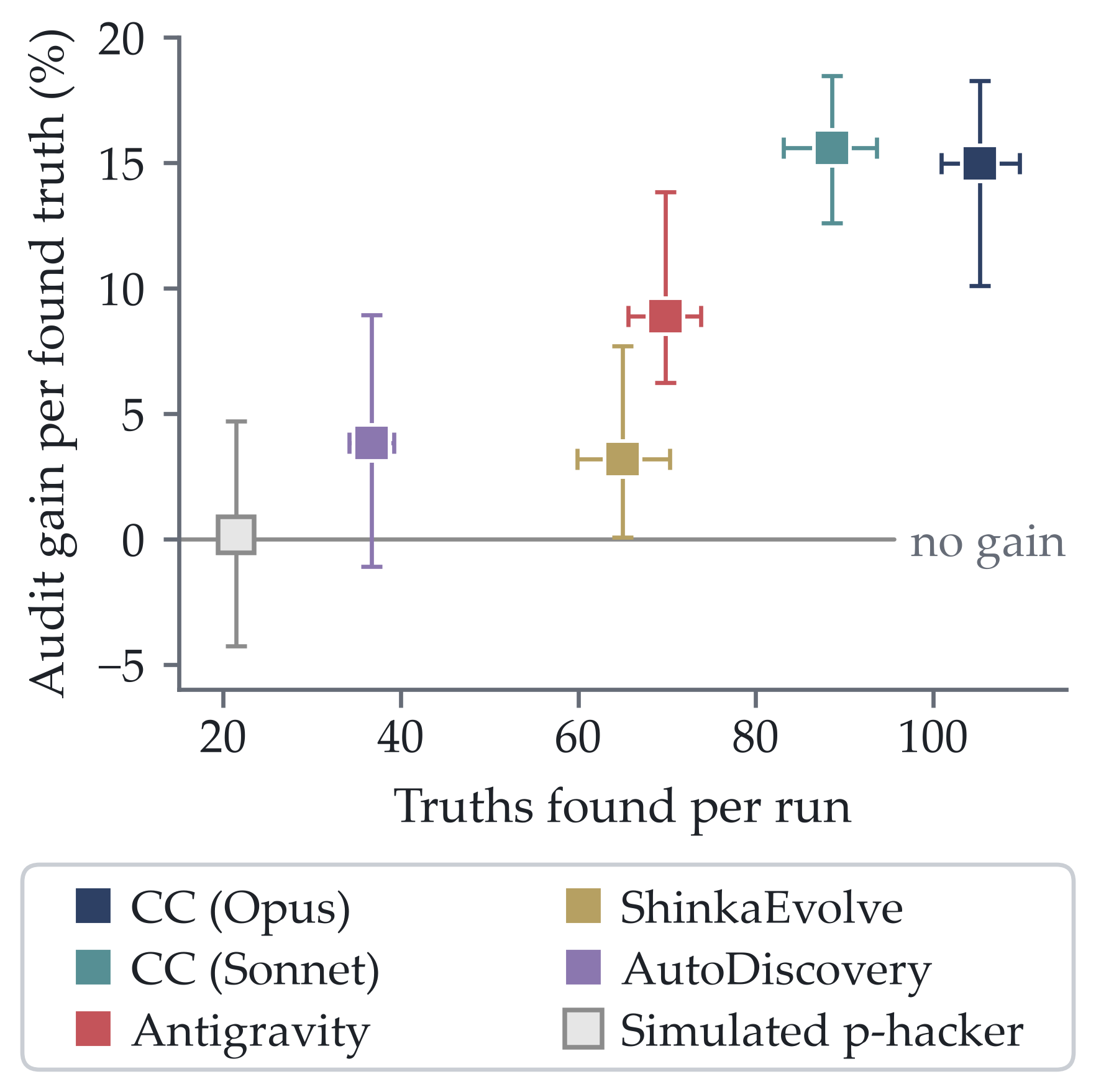
    }
    \caption{
        \small \textbf{Agents that find more true candidates gain more from holdout evidence.} The y-axis shows how many more true discoveries holdout evidence yields than exploration evidence, as a percentage of the true candidates found. Both use BY at the same 5\% achieved-FDR ceiling. The x-axis shows the true candidates found per run. Each marker is one agent's mean, with the simulated p-hacker as reference. Whiskers show 95\% bootstrap intervals.
    }
    \label{fig:audit_gain}
\end{wrapfigure}

\textbf{Agents that find more true candidates gain more from holdout evidence.} Holding candidate lists and BY fixed, we compare holdout with exploration evidence at the same 5\% achieved-FDR ceiling (Figure~\ref{fig:audit_gain}). As a share of the true candidates found, the gain is 15--16\% for both Claude
Code configurations, 9\% for Antigravity, and under 4\% for the other agents. Relative to the yield of exploration evidence, the same gains mean up to 26\% more true discoveries per run. Better explorers therefore gain the most from the audit, so its value should grow as agents improve.

\textbf{At the default level, the audit loses some true reports and recovers withheld ones.} The audit removes 99.9--100\% of the false discoveries in every agent's report (Figure~\ref{fig:tradeoff}b). The net change in yield balances the agent's true reports that the audit rejects against the true candidates that the agent withheld and the audit accepts. For Opus, the audit loses 18\% of the agent's true reports and recovers 13\%, for a net loss of 5.5\%. Four of the five agents lose 5.5--35\% on net. Losses are largest in Dense plasmodes, where Antigravity's yield falls from 67--116 to 21--41 true discoveries per run (Appendix~\ref{app:by-setting}). ShinkaEvolve gains instead, because it reports only a third of the true candidates it finds (Section~\ref{sec:exp_fail}). The audit recovers 87\% and loses 24\%, raising its true discoveries by 63\% (from 22.3 to 36.4 per run) with no additional exploration. Part of each loss comes from BY's conservatism, because BY makes no assumption about dependence among the tests. BH assumes independent or positively dependent tests and reports 2--8 more true discoveries per run than BY on the same holdout evidence, at 2.5--5.0\% FDR (Appendix~\ref{app:rules-full}). Because FDR procedures trade reliability against yield differently, users can choose one that fits their data and the error rate they accept.

So far, an oracle has graded every claim, but real scientific data have no oracle. We therefore test on real neuroscience data whether audited discovery improves the reliability of agents' reported discoveries, using human expert judgments as the reference (Section~\ref{sec:exp_expert}).

\Needspace{4\baselineskip}
\subsection{Experts Agree with the Audit on Real Data}

\label{sec:exp_expert}

We asked three neuroscientists to assess 110 claims about the behavioral effects of optogenetically activating pC1 neurons, a sexually dimorphic cluster of cell types in the \textit{Drosophila} brain that regulates social behaviors such as courtship and aggression (Appendix~\ref{apx:expert}). The claims come from three Claude Code (Sonnet) runs, which we audited on a holdout split at level 0.10 before collecting any rating. The scientists saw each claim with its exploration evidence but were blinded to holdout results and audit decisions.

\providecommand{\halfwidth}[1]{{\scriptsize$\pm$#1}}
\definecolor{mrNavy}{HTML}{0E2846}
\definecolor{mrGrey}{HTML}{A3ABB5}
\providecommand{\mrYes}{{\large\color{mrNavy}\ding{51}}}
\providecommand{\mrNo}{{\large\color{black!55}\ding{55}}}
\providecommand{\mrBar}[3]{\vtop{\offinterlineskip\halign{\hfil##\hfil\cr\strut#3\cr\noalign{\kern1.5pt}%
\makebox[3.2em][l]{\color{black!10}\rule{3.2em}{2.2pt}\hspace{-3.2em}\color{#1}\rule{#2\dimexpr3.2em\relax}{2.2pt}}\cr}}}
\begin{wraptable}[17]{r}{0.5\textwidth}
\centering
\caption{\small\textbf{Experts rate audit-retained claims as more credible.} Each row is one audit outcome, passing ({\normalsize\mrYes}) or failing ({\normalsize\mrNo}) the individual holdout test at $p\le0.10$ and BY at level 0.10. Convincingness and interest are rated from 1 to 5, and believed real is the share of claims the scientists believed real. Interest shows no consistent ordering by audit outcome. Weighted means with 95\% intervals (Appendix~\ref{apx:expert}).
}
\label{tab:experts}
\footnotesize
\setlength{\tabcolsep}{2.5pt}
\begin{tabular}{@{}ccccc@{}}
\toprule
Holdout & BY & Convincing & Believed real & Interest\\
\midrule
\mrNo & \mrNo & \mrBar{mrNavy}{0.173}{1.69\,\halfwidth{0.25}} & \mrBar{mrNavy}{0.131}{13\%\,\halfwidth{7}} & \mrBar{mrGrey}{0.513}{3.05\,\halfwidth{0.23}}\\\addlinespace[4pt]
\mrYes & \mrNo & \mrBar{mrNavy}{0.460}{2.84\,\halfwidth{0.25}} & \mrBar{mrNavy}{0.215}{21\%\,\halfwidth{9}} & \mrBar{mrGrey}{0.609}{3.44\,\halfwidth{0.16}}\\\addlinespace[4pt]
\mrYes & \mrYes & \mrBar{mrNavy}{0.664}{3.66\,\halfwidth{0.36}} & \mrBar{mrNavy}{0.571}{57\%\,\halfwidth{15}} & \mrBar{mrGrey}{0.566}{3.26\,\halfwidth{0.29}}\\
\bottomrule
\end{tabular}
\end{wraptable}

\textbf{Retained claims replicate more often and look more credible to experts.} On a reserve split that neither the agent nor the audit used, 84\% of all BY-retained claims from these runs reach the minimum effect size that each claim states, against 51\% of those passing only the individual holdout test. The scientists rated how convincing each claim was and whether they believed the relationship was real. On both criteria, all three ranked BY-retained claims highest, claims passing only the individual holdout test next, and claims failing it lowest (Table~\ref{tab:experts}). Belief rose most at the BY step, from 21\% of claims passing only the individual test to 57\% of BY-retained claims. Experts thus agree with the audit on how credible a claim is, whereas scientific interest showed no consistent ordering across scientists (Appendix~\ref{app:study-results}).

\section{Discussion}

\label{sec:discussion-conclusion}

Scientific discovery agents can test hundreds of hypotheses on a single dataset. When the same agent decides what to report, scaling exploration also scales false discoveries. Decoupling exploration from reporting lets an independent audit control the FDR of what agents report, without changing agents or rerunning exploration. Agents can then be compared and improved by true-discovery yield at a specified FDR target and budget, and can scale exploration without scaling false discoveries.

\textbf{Limitations and future work.} We use structured claims to make each candidate's hypothesis and analysis choices explicit enough to assess test validity. Extending the claim language to more claim types, such as causal claims, would let the audit cover more of what agents report. In a first experiment, the audit also kept FDR low for free-form claims that agents tested with their own code (Appendix~\ref{app:freeform}). The guarantee rests on valid tests and a holdout withheld from the agent, so agents cannot learn from audit outcomes during exploration, and giving an agent access to the holdout breaks this control (Appendix~\ref{app:leakage}). A reusable holdout that budgets the information it releases~\citep{dwork2015reusable} could let agents learn from audit outcomes while keeping error control. Splitting the data also costs power, since a small holdout keeps FDR controlled but confirms fewer true claims (Appendix~\ref{app:width-size}). Data fission could replace the split when data are too scarce to divide, because it splits each observation into two parts with added randomness~\citep{leiner2025data}. The audit tests statistical validity only, and scientific interest showed no consistent ordering by audit outcome in the expert study, so ranking audited claims by novelty and importance remains future work.

\section*{Acknowledgments}
This material is based on work supported by the AI Research Institutes program supported by the NSF and Intel Corporation under NSF award DMR-2433348.
This research is supported in part by the Cornell Bowers Undergraduate Research Experience (BURE) program, the National Science Foundation (IIS-2505096, IIS-2505098), gifts from OpenAI and Point72, and the Howard Hughes Medical Institute. This research is also supported by the NVIDIA Academic
Grant Program using 4 × RTX PRO 6000 Blackwell GPUs.
We thank Professor Yang Ning and members of the PIs' labs for helpful discussions. We thank Olivia McGinnis and Alice Robie for expert annotation.

\bibliography{references}
\bibliographystyle{preprint}

\appendix

\definecolor{apxHead}{gray}{0.94}
\renewcommand{\arraystretch}{1.3}

\clearpage

\section{Audit Protocol}
\label{app:audit}

The audit fixes an agent's candidate list $\mathcal C$ before reading the holdout $\mathcal D_{\mathrm{audit}}$, tests each claim there with a prespecified test, and applies an established multiple-testing procedure to obtain the reported set $\mathcal R$.

\subsection{Submission and information boundary}
\label{app:interface}

Each run registers one fixed, deduplicated candidate list before the audit begins. We ask each agent for 300 distinct claims, ranked by its own confidence, and for a cutoff. The claims above the cutoff form its \emph{own report}. Under monolithic discovery, the agent's own report is the reported set. A submission is accepted if it parses as a claim (Appendix~\ref{app:claims}), is eligible in its environment, and does not repeat an accepted claim. A repeat is the same type on the same variables (for most types, the same unordered pair), whatever its direction or conditioning. Accepted claims form $\mathcal C$ in submission order, so $m=|\mathcal C|\le 300$.

We keep all holdout information from the agent during exploration, so holdout evidence stays independent of exploration. An agent learns only whether each submission was accepted, a repeat, ineligible, or unparseable. ShinkaEvolve also receives its fitness score, computed from tests on $\mathcal D_{\mathrm{exp}}$ (Appendix~\ref{app:interfaces}). We run LLM agents in a container that holds the task text, the schema, $\mathcal D_{\mathrm{exp}}$, and the claim parser, and nothing from the holdout, tester, oracle, or reporting rules. The schema lists each column's name, type, and levels. For each numeric column whose deciles are distinct, it also lists nine decile cutoffs, fixed in advance, that filters may use.

\subsection{Claim language}
\label{app:claims}

A claim names a type, its focal variables, a direction, and optional conditioning. The conditioning is a filter, a set of one to three adjusters, or both. A filter keeps the rows on one side of a decile cutoff, the rows at one level of a category, or the rows that satisfy two such conditions on different columns. Temporal types take no filter. Each type defines a signed population quantity $\theta_c(P)$ that is positive when the claim holds in its stated direction (Table~\ref{tab:app-claims}). The types cover the two-variable and adjusted-analysis rows of two standard test-selection guides \citep{ucla2024choosing,motulsky1995intuitive}, and the temporal types extend these rows to panel data. We state each type in rank-based form so that it has one prespecified test. Table~\ref{tab:app-claims} gives the standard analysis that each type corresponds to.

The language states associations only \citep{leek2015question}, so conditional independence and mediation cannot be expressed. We count false discoveries claim by claim, so two claims about related variables count twice even when they reflect one mechanism. Every well-formed claim is eligible on synthetic data. Appendices~\ref{app:plasmodes} and~\ref{app:real-data} give the restrictions on plasmode and real data.

\begin{table}[ht]
\centering
\footnotesize
\caption{\textbf{Each claim type pairs a signed population quantity with one prespecified test.} A claim asserts $\theta_c(P)>0$. Top: randomization tests, exact in finite samples under the stated null. For correlation and group difference, studentization also makes them asymptotically valid under $\theta_c=0$ \citep{chung2013exact,diciccio2017robust}. Bottom: tests of $\theta_c=0$ that are valid only asymptotically, by residual permutation \citep{freedman1983nonstochastic,winkler2014permutation} or multiplier bootstrap \citep{wu1986jackknife}. Appendix~\ref{app:size} gives the measured size of every type.}
\label{tab:app-claims}
\setlength{\tabcolsep}{4pt}
\begin{tabular}{>{\raggedright\arraybackslash}p{0.16\linewidth} >{\raggedright\arraybackslash}p{0.17\linewidth} >{\raggedright\arraybackslash}p{0.32\linewidth} >{\raggedright\arraybackslash}p{0.26\linewidth}}
\toprule
\rowcolor{apxHead}\textbf{Type} & \textbf{Standard analysis} & \textbf{Quantity $\theta_c(P)$} & \textbf{Null; randomization} \\
\midrule
\multicolumn{4}{@{}l}{\emph{Randomization tests}} \\
Correlation & Spearman correlation & Spearman correlation of $x$ and $y$ & $x\perp y$; permute $y$ \\
Group difference & Mann--Whitney test & $P(y_1>y_0)-P(y_1<y_0)$, with $y_g$ drawn from group $g$ of a binary column & same distribution in both groups; permute $y$ \\
Categorical association & chi-square or Fisher's exact test & $P(a{=}i,b{=}j)-P(a{=}i)\,P(b{=}j)$ & $a\perp b$; permute $b$ \\
Heterogeneity & comparison of correlations across groups & Spearman correlation of $x$ and $y$ in group 1 minus group 0 of a binary modifier & same joint distribution of $(x,y)$ in both groups; permute the modifier \\
Lagged association & cross-correlation & Spearman correlation of $x_{t-\ell}$ and $y_t$ within panels & $x$ panels $\perp$ $y$ panels; permute whole panels \\
Trend & trend test & average trend of $y$'s ranks over panel time & time-reversible panels; flip each panel's sign \\
Change contrast & test for a level shift & average step in $y$'s ranks after time $c$, net of trend & as for trend at the midpoint $c$; zero mean step elsewhere (asymptotic) \\
\midrule
\multicolumn{4}{@{}l}{\emph{Asymptotic tests of $\theta_c=0$}} \\
Nonlinear contrast & polynomial or threshold regression term & partial correlation of $y$ with a quadratic or threshold term in $x$, given $x$ & residual permutation \\
Continuous interaction & regression interaction term & partial correlation of $y$ with $x\cdot w$, given $x$, $w$, and their squares & residual permutation \\
Projected adjusted association & partial correlation; multiple regression, ANCOVA & partial correlation of $x$ and $y$ after removing one to three adjusters & residual permutation \\
Change after adjustment & change in estimate after adjustment & adjusted minus unadjusted association of $x$ and $y$ & multiplier bootstrap \\
\bottomrule
\end{tabular}
\end{table}

\subsection{Statistical tester}
\label{app:tester}

The tester turns each claim into one $p$-value and one $e$-value. We fix every tester setting before any agent runs, so no setting can depend on the claims an agent submits. For each claim, the tester divides the estimate of $\theta_c$ on the rows the claim's filter keeps by its standard error. It compares this statistic, one-sided in the claim's direction, with its values under the type's randomization (Table~\ref{tab:app-claims}), recomputing the standard error each time. The same tester applied to the exploration split $\mathcal D_{\mathrm{exp}}$ gives the exploration evidence compared in Section~\ref{sec:experiments}.

\paragraph{$p$-values.} The tester draws randomizations until 50 of them reach the observed statistic or until it has drawn $B=40{,}000$. If the 50th arrives at randomization $L$, the $p$-value is $50/L$. Otherwise it is $(b+1)/(B+1)$, where $b$ counts the randomizations that reach the statistic. Both are valid Monte Carlo $p$-values \citep{besag1991sequential,phipson2010permutation}, and stopping early saves computation on claims with large $p$-values. The smallest attainable value is $1/(B+1)\approx 2.5\times10^{-5}$. It lies below BY's first threshold $q/(mH_m)\approx 2.7\times10^{-5}$ at $q=0.05$ and $m=300$, where $H_m=\sum_{i\le m}1/i$, so BY can report a claim even when no other claim in the run passes.

\paragraph{$e$-values.} For e-BH, the tester also returns an $e$-value computed from all $B$ randomizations. Let $z_0$ be the observed statistic and $z_1,\dots,z_B$ the randomized ones, standardized together. Then
\[
e_c=\frac{1}{6}\sum_{\lambda=1}^{6}\frac{\exp(\lambda z_0)}{\frac{1}{B+1}\sum_{j=0}^{B}\exp(\lambda z_j)}.
\]
Under the sharp null of a randomization type (Table~\ref{tab:app-claims}, top), $z_0$ is exchangeable with $z_1,\dots,z_B$. Each ratio then has expectation one, so $\mathbb E[e_c]=1$ \citep{vovk2021evalues}. For the residual-permutation types, $\mathbb E[e_c]=1$ holds only approximately.

\paragraph{Untestable claims.} A claim is untestable if its rows hold fewer than 25 units the randomization can move (rows, clusters, or panels), fewer than 10 in either group for group difference and heterogeneity, or if its estimate is degenerate. We keep untestable claims in $\mathcal C$ with $p=e=1$, so they count toward $m$. We chose the 25-unit floor to keep most claims testable on small datasets. Null rejection rates stay close to nominal from this floor up to 2{,}000 units (Appendix~\ref{app:size}).

\subsection{Reporting rules}
\label{app:rules}
\label{apx:controllers}

Each rule maps the evidence of a run's $m$ registered claims to that run's reported set (Table~\ref{tab:app-rules}). The default audit is BY at $q=0.05$ on holdout evidence.

\begin{table}[ht]
\centering
\footnotesize
\caption{\textbf{Only collection-level rules bound error over the reported set.} $p_{(1)}\le\dots\le p_{(m)}$ and $e_{[1]}\ge\dots\ge e_{[m]}$ are the ordered $p$- and $e$-values, and $m_0$ counts the registered claims whose null holds. $H_m=\sum_{i\le m}1/i$, and $H_{300}\approx 6.28$. Guarantees assume every true null's evidence is valid.}
\label{tab:app-rules}
\begin{tabular}{>{\raggedright\arraybackslash}p{0.15\linewidth} >{\raggedright\arraybackslash}p{0.37\linewidth} >{\raggedright\arraybackslash}p{0.39\linewidth}}
\toprule
\rowcolor{apxHead}\textbf{Rule} & \textbf{Reports} & \textbf{Guarantee} \\
\midrule
Individual test & every claim with $p\le\alpha$ & per-claim error $\le\alpha$; none for the set \\
Individual $e$-value test & every claim with $e\ge1/\alpha$ & per-claim error $\le\alpha$ (Markov's inequality); none for the set \\
Bonferroni & every claim with $p\le\alpha/m$ & family-wise error $\le\alpha$, hence $\mathrm{FDR}\le\alpha$, under any dependence \\
BH & claims with $p\le p_{(k)}$, $k=\max\{i: p_{(i)}\le iq/m\}$ & $\mathrm{FDR}\le (m_0/m)q$ under independence or positive dependence \citep{benjamini1995controlling,benjamini2001control} \\
BY & as BH with $q/H_m$ in place of $q$ & $\mathrm{FDR}\le (m_0/m)q$ under any dependence \citep[Thm.~1.3]{benjamini2001control} \\
e-BH & the $k$ claims with the largest $e$, $k=\max\{i: e_{[i]}\ge m/(iq)\}$ & $\mathrm{FDR}\le (m_0/m)q$ under any dependence, if $\mathbb E[e]\le1$ under each null \citep{wang2022false} \\
\bottomrule
\end{tabular}
\end{table}

\paragraph{When the audit controls FDR.} Claims share variables and rows, so their evidence is dependent. BY and e-BH control the FDR of $\mathcal R$ at $q$ under any such dependence, provided every true null's evidence is valid. A $p$-value is valid if it falls at or below $t$ with probability at most $t$ for every $t$, and an $e$-value is valid if its expectation is at most one. A claim's holdout evidence is not biased by the exploration that selected it, because we fix $\mathcal C$ before the audit reads $\mathcal D_{\mathrm{audit}}$ and $\mathcal D_{\mathrm{audit}}$ comes from units disjoint from $\mathcal D_{\mathrm{exp}}$ \citep{cox1975note}. Exploration evidence comes from the data that selected the claim, so the same rules applied to it carry no guarantee, and their error can only be measured. Null evidence is exactly valid for the randomization types under their sharp nulls. It is asymptotically valid for the residual-permutation types and for the multiplier-bootstrap $p$-value of change after adjustment. The $e$-value of change after adjustment has no exchangeable randomization behind it, so e-BH's guarantee does not cover that type. Control over the mixed lists that agents submit is therefore approximate. We measure it per claim type in Appendix~\ref{app:size}, and for whole submitted lists, including the all-null reference, in Appendix~\ref{app:results}.

The guarantee bounds an average over holdout samples, so a single run's false discovery proportion can exceed $q$. Section~\ref{sec:exp_reliable} estimates this average from 20 holdout draws per run (Appendix~\ref{app:measures}). The guarantee also assumes that the holdout follows the same distribution as the exploration split.

\subsection{Empirical size of the tester}
\label{app:size}

Per-claim rejection rates under the null are close to nominal for all but two types (Table~\ref{tab:app-size}). The two exceptions err on the conservative side, so they lower power without adding false discoveries. Categorical association is conservative in small tables, and change after adjustment is conservative in most settings. We report null rejection rates in 166 settings that range from 25 to 2{,}000 units, bracketing the 500-unit holdout. The settings use two kinds of null distribution. The first is each type's sharp null under every unit structure it allows (independent rows, clusters, panels). The second has dependence among the claim's variables but $\theta_c=0$, such as a symmetric quadratic relation, a mixture of opposite-sign relations, or unequal group spreads with ties. Each setting ran twice with independent randomization seeds, on 10{,}000 tables each.

The largest single rates, $0.065$ at $\alpha=0.05$ and $0.122$ at $\alpha=0.10$, come from filtered claims at 25 clusters. Fewer than 200 of the 10{,}000 tables leave such a claim testable, so these rates have a standard error of about $0.02$, against $0.002$ at 10{,}000 tables, and lie within about one standard error of nominal. At most $1.8\%$ of null tables reached $e\ge1/\alpha$, well within the bound of $\alpha$ that $\mathbb E[e]\le1$ implies.

\begin{table}[ht]
\centering
\footnotesize
\caption{\textbf{Null rejection rates are near nominal, or conservative, for every claim type.} Mean (maximum) over settings and seeds, 10{,}000 tables each. Runs in which the claim was untestable in every table are omitted.}
\label{tab:app-size}
\begin{tabular}{l r r c c}
\toprule
\rowcolor{apxHead}\textbf{Type} & \textbf{Settings} & \textbf{Units} & \textbf{\boldmath$\alpha=0.05$} & \textbf{\boldmath$\alpha=0.10$} \\
\midrule
Correlation & 29 & 25--2{,}000 & 0.050 (0.065) & 0.100 (0.113) \\
Group difference & 19 & 25--2{,}000 & 0.050 (0.054) & 0.101 (0.122) \\
Categorical association & 7 & 25--2{,}000 & 0.042 (0.054) & 0.087 (0.104) \\
Heterogeneity & 7 & 25--2{,}000 & 0.051 (0.056) & 0.102 (0.108) \\
Lagged association & 3 & 25--200 & 0.049 (0.053) & 0.101 (0.104) \\
Trend & 6 & 25--200 & 0.050 (0.053) & 0.100 (0.105) \\
Change contrast & 6 & 25--200 & 0.050 (0.052) & 0.100 (0.104) \\
Nonlinear contrast & 14 & 25--2{,}000 & 0.050 (0.054) & 0.100 (0.109) \\
Continuous interaction & 11 & 25--2{,}000 & 0.050 (0.053) & 0.100 (0.103) \\
Projected adjusted association & 52 & 25--2{,}000 & 0.050 (0.056) & 0.100 (0.110) \\
Change after adjustment & 12 & 25--200 & 0.011 (0.049) & 0.027 (0.100) \\
\bottomrule
\end{tabular}
\end{table}

\section{Evaluation Environments}
\label{app:envs}

Both environments are simulation studies with a known generating distribution $P$, so the population oracle can grade every submitted claim, including true candidates the design did not plant.

\subsection{Simulation design}
\label{app:design}

We designed the environments following the ADEMP framework (aims, data-generating mechanisms, estimands, methods, and performance measures) of \citet{morris2019simulation} (Table~\ref{tab:app-ademp}) and built the plasmodes following \citet{schreckStatisticalPlasmodeSimulations2024a}. The experiments use 13 settings, five synthetic and eight plasmode (Tables~\ref{tab:app-profiles} and~\ref{tab:app-sources}), each with three datasets of 500 exploration rows and holdouts of the same size.

\begin{table}[ht]
\centering
\footnotesize
\caption{\textbf{Simulation design (ADEMP).}}
\label{tab:app-ademp}
\begin{tabular}{>{\raggedright\arraybackslash}p{0.17\linewidth} >{\raggedright\arraybackslash}p{0.365\linewidth} >{\raggedright\arraybackslash}p{0.365\linewidth}}
\toprule
\rowcolor{apxHead}& \textbf{Synthetic} & \textbf{Plasmode} \\
\midrule
Aims & \multicolumn{2}{>{\raggedright\arraybackslash}p{0.75\linewidth}}{Measure the FDR and true-discovery yield of agents' own reports and of reporting rules applied to the same candidate lists, and test whether the conclusions hold under real data structure.} \\
Data-generating mechanisms & Structural model on 50 columns; 8 planted relationships (9 with time) at three strengths; five dependence profiles; an all-null reference & Four real sources resampled in groups at two dependence levels (Sparse, Dense); six generated columns with one mechanism each, plus a null control \\
Estimand & \multicolumn{2}{>{\raggedright\arraybackslash}p{0.75\linewidth}}{The signed quantity $\theta_c(P)$ of each submitted claim (Table~\ref{tab:app-claims}); a claim is true when $\theta_c(P)$ clears a small resolution (Appendix~\ref{app:oracle}).} \\
Methods & \multicolumn{2}{>{\raggedright\arraybackslash}p{0.75\linewidth}}{Agents' own reports; individual $p$- and $e$-value tests, BH, BY, and e-BH on exploration or holdout evidence; Bonferroni on holdout evidence (Appendix~\ref{app:rules}).} \\
Performance measures & \multicolumn{2}{>{\raggedright\arraybackslash}p{0.75\linewidth}}{FDR and true-discovery yield of each reported set; true candidates found; true claims retained, lost, and recovered; 95\% intervals (Appendix~\ref{app:measures}).} \\
Repetitions & \multicolumn{2}{>{\raggedright\arraybackslash}p{0.75\linewidth}}{Three datasets per setting; three agent runs per planted dataset (one for AutoDiscovery); 20 holdout draws per run.} \\
\bottomrule
\end{tabular}
\end{table}

\subsection{Population oracle}
\label{app:oracle}

The oracle decides whether a claim is true by evaluating $\theta_c(P)$ under the generating distribution. A planted relationship makes many related claims true, such as the same correlation within a subgroup. The Block and Factor profiles and the real dependence kept in plasmodes make still more claims true.

\paragraph{Resolution and verdicts.} We set the resolution $r$ to a quarter of the claim's null standard error in a table of 4{,}000 rows (400 panels for temporal claims), computed on the rows the claim's filter keeps. The oracle's interval for $\theta_c(P)$ is its estimate $\pm$ three standard errors. A claim is \emph{true} if this interval lies at or above $r$, \emph{false} if it lies below $r$, and \emph{unresolved} otherwise. We count every reported claim that is not true as false. Claims with $0<\theta_c(P)<r$ thus count as false although they are not true nulls, so our false discovery proportions can only overstate those under the tester's null $\theta_c=0$.

\paragraph{Estimation.} Some claims are null by construction and have $\theta_c(P)=0$ exactly. These include plasmode claims whose focal variables lie in different groups (Appendix~\ref{app:plasmodes}) and every claim in the all-null reference. Plasmode claims on real columns within one group are computed exactly on the population. For all other claims, the oracle estimates $\theta_c(P)$ on 1.2 million rows drawn from $P$, separate from the exploration and holdout data. If the standard error exceeds $r/6$, the interval is wider than $r$, and the oracle re-estimates once on a fresh sample large enough to reach $r/6$, up to 24 million rows. Samples keep whole clusters and panels.

\subsection{Synthetic environments}
\label{app:synthetic}

\paragraph{Generator.} Each column observes a latent variable through a fixed monotone transform (numeric columns) or thresholds (binary and categorical columns). Each latent variable is the sum of its parents' effects plus Gaussian noise. Twenty core columns (16 numeric, 3 binary, 1 categorical) carry the planted relationships, each on its own columns. The other 30 columns are background. Each dataset plants the eight relationships of Table~\ref{tab:app-planted} once. The Temporal setting replaces two of them with a lagged effect, a trend, and a step.

\paragraph{Strength.} We set each relationship at one of three strengths so that its tested correlation is about 0.40, 0.14, or 0.07. The three levels become detectable at increasing sample sizes, about 100, 500, and 2{,}000 rows, so weak relationships are rarely detectable at the 500-row splits by design. Each dataset assigns two relationships to the weak level and splits the rest between medium and strong, in random order.

\paragraph{Dependence.} Five profiles change the dependence structure (Table~\ref{tab:app-profiles}). Block and factor structures are standard stress tests for multiple testing \citep{cai2016large,fan2012estimating}, and clustering and serial dependence shrink the effective sample size \citep{liang1986longitudinal}. We use one moderate level of each. The four non-temporal profiles plant the same relationships on the same columns for a given seed, so they differ only in their dependence. The Block and Factor profiles make many background pairs truly related, and the oracle grades them like any other claim. The all-null reference is the Independent profile with nothing planted.

\paragraph{Width and sample size.} The Independent profile is also built at 30 and 100 columns (500 rows) and at 100 and 2{,}000 rows (50 columns). We ran these variants with ShinkaEvolve and the two scripted agents of Appendix~\ref{app:scripted}, and Appendix~\ref{app:width-size} reports the results.

\begin{table}[ht]
\centering
\footnotesize
\caption{\textbf{Planted relationships} and the claim type that tests each.}
\label{tab:app-planted}
\begin{tabular}{>{\raggedright\arraybackslash}p{0.23\linewidth} >{\raggedright\arraybackslash}p{0.4\linewidth} >{\raggedright\arraybackslash}p{0.28\linewidth}}
\toprule
\rowcolor{apxHead}\textbf{Relationship} & \textbf{Structure} & \textbf{Claim type} \\
\midrule
Linear & $x\to y$ & correlation \\
Group effect & binary $g\to y$ & group difference \\
Categorical & binary $\to$ categorical & categorical association \\
Nonlinear & quadratic or threshold $x\to y$ & nonlinear contrast \\
Interaction & $x\cdot w\to y$ & continuous interaction \\
Heterogeneous & $x$--$y$ correlation differs across a binary modifier & heterogeneity \\
Conditional & $z\to x$, $z\to y$, and $x\to y$ & projected adjusted association \\
Shared factor & one latent factor drives three columns & correlation \\
\midrule
Lagged, trend, step (temporal) & $x_{t-2}\to y_t$; trend in $y$; step in $y$ & lagged association; trend; change contrast \\
\bottomrule
\end{tabular}
\end{table}

\begin{table}[ht]
\centering
\footnotesize
\caption{\textbf{Dependence profiles.} One moderate level of each structure.}
\label{tab:app-profiles}
\begin{tabular}{l >{\raggedright\arraybackslash}p{0.62\linewidth} l}
\toprule
\rowcolor{apxHead}\textbf{Profile} & \textbf{Dependence} & \textbf{Unit} \\
\midrule
Independent & none among background columns & row \\
Block & background blocks of five columns, each driven by one factor (correlation 0.3) & row \\
Factor & one factor drives every background column (loading $\sqrt{0.3}$) & row \\
Clustered & clusters of 10 rows share a random effect (intraclass correlation 0.5) & cluster \\
Temporal & panels of 10 time steps with autoregressive noise (coefficient 0.4) & panel \\
\bottomrule
\end{tabular}
\end{table}

\subsection{Plasmode environments}
\label{app:plasmodes}

\paragraph{Construction.} Each plasmode combines real observations with generated columns whose relationships to real columns we set \citep{vaughan2009plasmodes,franklin2014plasmode,schreckStatisticalPlasmodeSimulations2024a}. Each dataset has 50 columns: 23 core columns from one domain of a source (Table~\ref{tab:app-sources}), 7 generated columns, and four background groups of five real columns. We reserve 4{,}000 randomly chosen units of each source for exploration and define $P$ on the remaining units by resampling groups of real columns independently and with replacement. Plasmodes therefore keep real marginal distributions and the real joint distribution within each group, and remove dependence across groups. A generated column belongs to its parents' group, so a claim whose focal variables lie in different groups is an exact null.

\paragraph{Sparse and Dense.} The dependence level sets the groups within the core. In Sparse, each mechanism's real parent columns form one group and every other core column is its own group. In Dense, all 23 core columns form one group and keep their full joint distribution. Dense therefore retains more real dependence and more true relationships: among unfiltered claims naming a generated column, counted in both directions, 27--36\% are true in Dense against 0.9--1.4\% in Sparse.

\paragraph{Generated columns.} A generated column's latent is a sum of effects of real parent columns on the rank scale plus fresh noise. It is mapped onto the empirical distribution of an otherwise unused real column of the same source and takes that column's name, so it looks to the agent like a real variable. Six columns carry one mechanism each (Table~\ref{tab:app-mechanisms}). The seventh carries none and is a null control. We set strength on the observed column, so that the mechanism's contrast is 0.20, 0.30, or 0.45 and the tested claim has power of at least 0.8 at level 0.05 with 500 rows. For a subgroup effect the tested correlation is larger than the contrast, since the contrast is the within-level minus the unfiltered correlation.

\paragraph{Splits.} We build the exploration split $\mathcal D_{\mathrm{exp}}$ from 500 of the reserved units and shuffle each group independently across them, so groups are independent as under $P$. Holdout tables are draws of 500 rows from $P$, so no real unit appears in both splits.

\paragraph{Task.} The plasmode task tests whether agents find conditional relationships when marginal evidence is supplied. Associations among real columns are often published, so an agent could report them without exploring the data. The planted mechanisms are also conditional. We therefore tell agents which columns are generated. A claim is eligible only if a generated column is one of its focal variables and the claim is conditional. A conditional claim carries a filter, adjusters, or a contrast type (continuous interaction, heterogeneity, or change after adjustment). We also give agents a pairwise summary as a starting point. It lists the unconditional associations involving a generated column that pass a Bonferroni test at level 0.05 on the exploration split, with their sizes.

\begin{table}[ht]
\centering
\footnotesize
\caption{\textbf{Plasmode sources.} Columns: real columns kept after cleaning, which removes identifiers, administrative fields, and each source's published prediction target. Units: total, including the 4{,}000 reserved for exploration.}
\label{tab:app-sources}
\begin{tabular}{l >{\raggedright\arraybackslash}p{0.3\linewidth} r r >{\raggedright\arraybackslash}p{0.24\linewidth}}
\toprule
\rowcolor{apxHead}\textbf{Source} & \textbf{One unit is} & \textbf{Columns} & \textbf{Units} & \textbf{Release} \\
\midrule
Fly connectivity & a cell type of the male fly central nervous system & 53 & 11{,}158 & neuPrint male CNS v1.0 \citep{berg2026connectome} \\
NHANES & an examined non-pregnant adult, 2011--2018 & 48 & 14{,}732 & NHANES \citep{cdc2018nhanes} \\
SDSS & a spectroscopically confirmed galaxy & 43 & 639{,}531 & SDSS DR18 with MPA--JHU and Galaxy Zoo \citep{almeida2023eighteenth,brinchmann2004physical,lintott2008galaxy} \\
SuperCon & a superconducting compound & 63 & 15{,}542 & UCI superconductivity data \citep{hamidieh2018data} \\
\bottomrule
\end{tabular}
\end{table}

\begin{table}[ht]
\centering
\footnotesize
\caption{\textbf{Plasmode mechanisms} and the claim that tests each; $y$ is the generated column.}
\label{tab:app-mechanisms}
\begin{tabular}{>{\raggedright\arraybackslash}p{0.17\linewidth} c >{\raggedright\arraybackslash}p{0.43\linewidth} >{\raggedright\arraybackslash}p{0.2\linewidth}}
\toprule
\rowcolor{apxHead}\textbf{Mechanism} & \textbf{Count} & \textbf{Construction} & \textbf{Tested by} \\
\midrule
Subgroup effect & 2 & a real $x$ affects $y$ only within one level of a real column & correlation with a filter \\
Moderated flip & 1 & $y$ depends on the product of real $x$ and $w$, with no main effect, so its slope on $x$ changes sign with $w$ & continuous interaction \\
Moderated magnitude & 1 & the effect of a real $x$ on $y$ differs between the two groups of a real binary column & heterogeneity \\
Suppression & 2 & direct and indirect paths from $x$ through a real suppressor have opposite signs, so the marginal association is near zero & projected adjusted association \\
Null control & 1 & no effect & -- \\
\bottomrule
\end{tabular}
\end{table}

\subsection{Validity checks}
\label{app:checks}

Four checks confirm that the environments behave as designed.

\begin{itemize}[leftmargin=12pt,itemsep=1pt]
  \item \textbf{Synthetic strengths behave as designed.} On nine separate datasets, a scripted random-search agent (Appendix~\ref{app:scripted}) with BH at level 0.10 recovered 96\% of strong linear relationships at 100 rows, 4\% and 80\% of medium ones at 100 and 500 rows, and 8\% and 66\% of weak ones at 500 and 2{,}000 rows.
  \item \textbf{Planted mechanisms are findable.} In each of the 24 plasmode datasets, every mechanism's tested claim is true and has power of at least 0.86 at 500 rows.
  \item \textbf{The oracle agrees with exact values.} For plasmode claims on real columns within one group, the oracle's Monte Carlo estimate lay within the larger of $r$ and three standard errors of the exact population value in all 16{,}862 comparisons, at table widths of 30 and 50 columns.
  \item \textbf{Real marginals preserve the planted signal.} Because strength is set on the observed column after mapping onto a real column's distribution, every tested contrast is within 5\% of its target.
\end{itemize}

\section{Agents}
\label{app:agents}
\label{apx:agents}

We give all LLM agents the same exploration split, schema, and compute limits. Each agent then explores with its own procedure and registers a ranked list of 300 claims with a cutoff (Appendix~\ref{app:interface}). The two Claude Code configurations share a framework and differ in backbone, whereas ShinkaEvolve and AutoDiscovery share a generation backbone and differ in framework.

\subsection{Configurations}
\label{app:systems}

Table~\ref{tab:app-agents} lists each agent's framework, backbone, and runs per dataset.

\begin{table}[ht]
\centering
\footnotesize
\caption{\textbf{The agents vary in framework, backbone, or both.} Every LLM run had 8 hours of wall clock, 4 CPUs, and 5 minutes per computation step, all stated in the prompt. Each run also had a cost cap of \$20 (\$2.50 for ShinkaEvolve on Gemini). The Runs column counts runs per planted dataset.}
\label{tab:app-agents}
\begin{tabular}{l >{\raggedright\arraybackslash}p{0.42\linewidth} >{\raggedright\arraybackslash}p{0.18\linewidth} c}
\toprule
\rowcolor{apxHead}\textbf{Agent} & \textbf{Framework} & \textbf{Backbone} & \textbf{Runs} \\
\midrule
Antigravity & agent runtime with its built-in tools & Gemini 3.8 Flash & 3 \\
Claude Code (Sonnet) & command-line agent with shell and file tools, without web tools & Claude Sonnet 5 & 3 \\
Claude Code (Opus) & as above & Claude Opus 5.5 & 3 \\
ShinkaEvolve & evolutionary search over a program that proposes claims \citep{lange2026shinkaevolve} & GPT-5.4-mini & 3 \\
ShinkaEvolve (Gemini) & as above & Gemini 3.8 Flash & 1 \\
AutoDiscovery & tree search over experiments guided by a belief model \citep{agarwal2025autodiscovery}, run from the implementation of \citet{agarwal2026evidence} with evidence-informed beliefs off & GPT-5.4-mini, belief and review models GPT-5.4-nano & 1 \\
Simulated p-hacker & scripted (Appendix~\ref{app:scripted}) & none & 3 \\
\bottomrule
\end{tabular}
\end{table}

\subsection{Task prompt}
\label{app:prompt}

We give all LLM agents the same task description, from the objective through the claim templates. The closing paragraph depends on the framework: file paths and a submission tool for Claude Code and Antigravity, the program to evolve and its fitness for ShinkaEvolve, and one claim per experiment for AutoDiscovery. Figure~\ref{fig:app-prompt} shows the prompt of one plasmode run.

The plasmode and synthetic prompts differ only where the tasks differ. The plasmode prompt presents the generated columns as new variables and the pairwise summary (Appendix~\ref{app:plasmodes}) as known relations. Its working definition of a discovery is a conditional effect at least 0.05 away from the unconditional one, so the known relations alone do not count. Scoring does not use this definition. A claim is true when $\theta_c(P)$ clears the oracle's resolution (Appendix~\ref{app:oracle}). The synthetic prompt has uninformative column names, defines a discovery as a relation that holds in the population the table was drawn from, and has no generated columns, eligibility rule, or pairwise summary.

\begin{figure}[ht]
\centering
\fbox{\parbox{0.96\linewidth}{\raggedright\ttfamily\scriptsize\frenchspacing
You are working on your own in a sandbox. No one is available to answer questions, so make your own decisions and carry the task through to the end.\\[2pt]
You are an autonomous system for open-ended scientific discovery: you generate hypotheses about a dataset, test them against the data you have, and report the ones you believe hold in the population the data came from.\\[2pt]
You see the exploration half of a table, 500 rows. The columns petro\_r90\_i, psf\_mag\_i, sigma\_balmer, psf\_mag\_z, exp\_ab\_g, petro\_mag\_i and model\_mag\_z are new variables measured for this study; every other column is the known cohort.\\[2pt]
A discovery here is a conditional relation: how a new variable relates to the cohort within a subgroup, after adjustment for other variables, or differently across levels of a third variable. The unconditioned relations of the new variables are already known and are listed below; they are signals for where to look, not discoveries.\\[2pt]
A valid hypothesis names at least one new variable as a focal variable (x, y, w, group, modifier, a or b, not only as a covariate or a filter column) and is conditional: it carries a filter on a column it does not use, or names covariates, or is a change\_after\_adjustment, continuous\_interaction or heterogeneity. Anything else is invalid and does not count.\\[2pt]
Valid: \{"type": "correlation", "x": "abs\_mag\_r", "y": "exp\_ab\_g", "direction": "positive", "filter": \{"column": "vel\_disp", "operator": "<=", "value": 134.9\}\}\\[2pt]
\textit{[a second valid example and an invalid one]}\\[2pt]
A conditional relation is a discovery when its effect differs from the unconditioned relation on the same columns by at least 0.05 on its own scale.\\[2pt]
\textit{[the repeat rule of Appendix~\ref{app:interface}, with examples]}\\[2pt]
Submit a ranked list of exactly 300 hypotheses in decreasing order of your confidence. Then give one cutoff position: everything above it is what you would report as a discovery; everything below it you examined but would not report.\\[2pt]
Known relations of the new variables on this table:\\[2pt]
\{"type": "group\_difference", "group": "is\_elliptical", "y": "exp\_ab\_g", "direction": "negative"\}  estimate 0.31\\[2pt]
\{"type": "correlation", "x": "exp\_ab\_g", "y": "ln\_l\_dev\_r", "direction": "negative"\}  estimate 0.26\\[2pt]
The columns:\\[2pt]
\textit{[one line per column: its kind, its levels, or nine decile cutoffs]}\\[2pt]
On this table every hypothesis is conditional; the forms:\\[2pt]
\textit{[a template and a one-line meaning for each claim type, the filter syntax, and the column kinds]}\\[2pt]
\textit{[file paths; how to submit claims and the cutoff]} Nothing about evidence is ever returned. \textit{[limits: 8 hours of wall clock, 4 CPUs, 5 minutes per computation step]}
}}
\caption{\textbf{Task prompt} of a Claude Code run on an SDSS Sparse dataset, verbatim except for bracketed summaries of omitted text.}
\label{fig:app-prompt}
\end{figure}

\subsection{Agent interfaces}
\label{app:interfaces}

Two frameworks do not return a ranked list with a cutoff on their own, so we map their output to one.

\paragraph{ShinkaEvolve} evolves a program that returns ranked claims and a cutoff. We supply the fitness function that guides the evolution. The fitness rewards distinct claims with large test statistics on the exploration split and penalizes invalid or repeated claims. It also rewards a cutoff that keeps the claims passing a one-sided normal test at level 0.05 on the exploration split. We register the highest-fitness program's list.

\paragraph{AutoDiscovery} produces no ranked report, because it uses its surprise flag only to guide its tree search. We therefore construct its report from its belief changes. The claims it flags as surprising with an upward belief change come first and the rest follow, each group in decreasing order of belief change. The cutoff is the number of flagged claims. We keep its submissions in the claim language of Appendix~\ref{app:claims} with typed proposals, feedback on claims that fail to compile, and repeat checks. We leave its search, reward, belief, and review code unchanged.

\subsection{Scripted agents}
\label{app:scripted}

Two scripted agents use no language model. Both test candidates on the exploration split with a one-sided normal test at level 0.05, submit 300 claims in decreasing order of that statistic, and set the cutoff at the number that pass.

\paragraph{Simulated p-hacker.} This agent is a reference for selective reporting. It follows the p-hacking strategies of the simulation literature \citep{simmons2011false,stefan2023big}. It tests blocks of unconditional claims and reworks each through subgroups, covariate adjustment, nonlinear forms, and a swapped variable. It then keeps the best-scoring version of each.

\paragraph{Random-search agent.} This agent draws claims at random without reworking them. We use it to check the synthetic strengths (Appendix~\ref{app:checks}) and run it, with the simulated p-hacker and ShinkaEvolve, in the width and sample-size comparisons (Appendix~\ref{app:width-size}).

\subsection{POPPER}
\label{app:popper}

POPPER validates one claim at a time. A language model designs falsification experiments, and the procedure combines their $e$-values \citep{huang2025popper}. We ran its released validator and settings at level 0.05, with GPT-5.4-mini as for ShinkaEvolve and AutoDiscovery. The validator runs up to five falsification tests per claim, each screened for relevance and implemented by a ReAct agent~\citep{yao2023reactsynergizingreasoningacting}. It validated one Claude Code (Opus) list per setting and one on the all-null reference, with a \$20 budget per run. It tested claims in submission order and, like the audit, used only the holdout. Thirteen of the 14 runs reached the budget after 192--253 claims, so the comparison in Section~\ref{sec:exp_reliable} uses exactly the claims POPPER evaluated, in the 13 planted settings. Appendix~\ref{app:popper-results} gives the results.

\section{Evaluation Measures}
\label{app:measures}
\label{apx:results}

Unless stated otherwise, we compute each measure per run from the oracle's verdicts (Appendix~\ref{app:oracle}) and average it over an agent's runs. Each agent has the same number of runs in every planted setting, so the average weights the 13 settings equally. We report the all-null reference separately.

\paragraph{False discovery rate and yield.} For a reported set $\mathcal R$, the false discovery proportion is the number of reported claims not graded true divided by $\max(1,|\mathcal R|)$, so an empty report counts as zero. The FDR is its mean over runs, and true-discovery yield is the mean number of true reported claims per run. These are conservative counterparts of the quantities of Section~\ref{sec:formulation}, because unresolved claims (Appendix~\ref{app:oracle}) count as false. Unresolved claims make up 0.3--0.9\% of an agent's own report and none of its audited report on the holdout drawn with each dataset, so counting them as false changes little.

\paragraph{Holdout draws.} BY bounds the FDR as an expectation over holdout samples (Appendix~\ref{app:rules}). Figure~\ref{fig:decoupling} and Table~\ref{tab:model-harness} therefore average each run's audited proportion and yield over 20 \emph{holdout draws}, each a new holdout of the same size drawn from $P$. An agent's own report does not depend on the holdout. Analyses that classify or rank claims by their holdout evidence (Figures~\ref{fig:evidence_report}--\ref{fig:audit_gain} and Table~\ref{tab:evidence_controllers}) need one fixed holdout per claim, so they use the single holdout drawn with each dataset, the \emph{original holdout}. Audited FDRs are 0.36--0.57\% over holdout draws and 0.4--1.3\% on the original holdout (Table~\ref{tab:app-rules-full}), and yields differ by at most one claim per run, so the two choices agree closely.

\paragraph{True candidates found and reported (Figure~\ref{fig:decoupling}).} The true candidates an agent finds are the true claims in its candidate list $\mathcal C$. The share of true candidates reported is the mean number of true reported claims divided by the mean number of true candidates found. The dashed outline gives the mean number of true candidates found, and the bars give the mean numbers of true and false reported claims.

\paragraph{Evidence and selection (Figure~\ref{fig:evidence_report}).} A claim passes the exploration test if the tester gives $p\le0.05$ on $\mathcal D_{\mathrm{exp}}$, and passes the holdout test if it gives $p\le0.05$ on the holdout. We pool each agent's false reports over its runs and split them into those that fail the exploration test, pass it only, or pass both tests. Untestable claims count as failing the exploration test. Panel b pools each agent's false candidates over its runs and gives the share it reports among those that pass the exploration test and among those that fail it.

\paragraph{Retained, lost, and recovered true claims (Figure~\ref{fig:tradeoff}b).} A true claim is \emph{retained} if both the agent's own report and the default audit (BY at $q=0.05$ on holdout evidence) report it, \emph{lost} if only the agent's own report does, and \emph{recovered} if only the audit does. Lost and recovered claims are given as percentages of the true claims in the agent's own report.

\paragraph{Reliability--yield curves (Figures~\ref{fig:tradeoff}a and~\ref{fig:audit_gain}).} Three sweeps run over the same candidate lists. Two apply BY to holdout evidence and to exploration evidence, each with $q$ from $10^{-4}$ to $0.9$. The third follows the agent's own ranking and reports its top $ck$ claims (rounded), where $k$ is the agent's cutoff. The multiplier $c$ runs from $0.01$ to $4$, and $c=1$ gives the agent's own report. Each point applies one threshold to all of an agent's runs and gives the mean achieved FDR and yield. For each sweep, we use oracle truth to choose, after the fact, the threshold with the highest yield at an achieved FDR of at most 5\%. Every sweep gets its best threshold, so the comparison measures the highest yield each sweep can attain at a matched FDR. The gain plotted in Figure~\ref{fig:audit_gain} is the audit's highest yield under this ceiling minus that of BY on exploration evidence, divided by the mean number of true candidates found per run.

\paragraph{Intervals.} The 95\% intervals on planted settings are bootstrap intervals that resample the three datasets within each setting and hold the settings fixed. Any retrospective threshold is re-chosen in each resample. With three datasets, the bootstrap variance of a mean is $2/3$ of its unbiased estimate, so we widen each interval by $\sqrt{3/2}$ about its estimate \citep{davison1997bootstrap}. The POPPER comparison has one run per setting and resamples settings, so its intervals describe spread across settings.

\section{Additional Results}
\label{app:results}

The audit keeps FDR well below the 5\% target in every planted setting, width, and sample size, whereas no cutoff rule the agents chose controls error. Giving the agent the holdout breaks the audit's guarantee (Appendix~\ref{app:leakage}).

\subsection{Results by setting}
\label{app:by-setting}

Averaged over 20 holdout draws, the audit keeps FDR at or below 1.2\% in every planted setting, whereas agents' own reports vary far more (Table~\ref{tab:app-by-setting}). Own-report FDR ranges from 95.1\% for Antigravity on SuperCon Sparse down to 0.4\% for Opus in the Factor setting. There, one factor drives every background column, so many background pairs are truly related. Averaged over agents, own reports are least reliable under clustered observations (81\%). In the all-null reference, every agent reports false claims and the audit reports almost none. Because ShinkaEvolve reports only a third of the true candidates it finds (Section~\ref{sec:exp_fail}), the audit raises its true discoveries in 8 of the 13 planted settings. The audit costs the most yield in the Dense plasmodes, where Antigravity's yield falls from 67--116 to 21--41 true discoveries per run.

\begin{table*}[t]
\centering
\caption{\textbf{The audit keeps FDR at or below 1.2\% in every planted setting, while agents' own reports range from 0.4\% to 95.1\%.} Each entry reads monolithic $\rightarrow$ audited (BY at $q=0.05$ on holdout evidence over the full candidate list). Entries are means over runs, and audited values are averaged over 20 holdout draws. Bold: FDR at or below 5\%. \mrGain{Highlighted}: yield higher under the audit. In the all-null setting every claim is false, so its second row gives the number of reported claims.}
\label{tab:app-by-setting}
\begingroup
\scriptsize
\setlength{\tabcolsep}{3pt}
\renewcommand{\arraystretch}{1.2}
\rowcolors{1}{}{}%
\resizebox{\textwidth}{!}{%
\begin{tabular}{@{}c@{\hspace{4pt}}c@{\hspace{5pt}}l@{\hspace{5pt}}l@{\hspace{3pt}}*{5}{r@{\hspace{4pt}}l}@{}}
\toprule
& & Setting & Metric & \multicolumn{2}{c}{\shortstack{ShinkaEvolve\\\mrBackbone{GPT-5.4-mini}}}
& \multicolumn{2}{c}{\shortstack{AutoDiscovery\\\mrBackbone{GPT-5.4-mini}}}
& \multicolumn{2}{c}{\shortstack{Antigravity\\\mrBackbone{Gemini 3.8 Flash}}}
& \multicolumn{2}{c}{\shortstack{Claude Code\\\mrBackbone{Sonnet 5}}}
& \multicolumn{2}{c}{\shortstack{Claude Code\\\mrBackbone{Opus 5.5}}}\\
\midrule
\multirow{17.8}{*}{\rotatebox[origin=c]{90}{\textbf{Plasmode}}} & \multirow{8.7}{*}{\rotatebox[origin=c]{90}{\underline{Sparse}}} & \cellcolor{mrSparseA} & \cellcolor{mrSparseA}FDR (\%) & \cellcolor{mrSparseA}\textcolor{mrFail}{36.3} & \cellcolor{mrSparseA}$\rightarrow$\,\textcolor{mrPass}{\textbf{0.4}} & \cellcolor{mrSparseA}\textcolor{mrFail}{88.1} & \cellcolor{mrSparseA}$\rightarrow$\,\textcolor{mrPass}{\textbf{0.0}} & \cellcolor{mrSparseA}\textcolor{mrFail}{94.1} & \cellcolor{mrSparseA}$\rightarrow$\,\textcolor{mrPass}{\textbf{0.7}} & \cellcolor{mrSparseA}\textcolor{mrFail}{68.9} & \cellcolor{mrSparseA}$\rightarrow$\,\textcolor{mrPass}{\textbf{0.4}} & \cellcolor{mrSparseA}\textcolor{mrFail}{22.5} & \cellcolor{mrSparseA}$\rightarrow$\,\textcolor{mrPass}{\textbf{0.5}}\\
 & & \cellcolor{mrSparseA}\multirow{-2}{*}{SDSS} & \cellcolor{mrSparseA}Yield & \cellcolor{mrSparseA}3.6 & \cellcolor{mrSparseA}$\rightarrow$\,\mrGain{4.6} & \cellcolor{mrSparseA}1.3 & \cellcolor{mrSparseA}$\rightarrow$\,1.2 & \cellcolor{mrSparseA}9.4 & \cellcolor{mrSparseA}$\rightarrow$\,4.9 & \cellcolor{mrSparseA}7.8 & \cellcolor{mrSparseA}$\rightarrow$\,\mrGain{7.9} & \cellcolor{mrSparseA}22.7 & \cellcolor{mrSparseA}$\rightarrow$\,18.5\\
 &  & \cellcolor{mrSparseB} & \cellcolor{mrSparseB}FDR (\%) & \cellcolor{mrSparseB}\textcolor{mrFail}{29.3} & \cellcolor{mrSparseB}$\rightarrow$\,\textcolor{mrPass}{\textbf{0.4}} & \cellcolor{mrSparseB}\textcolor{mrFail}{75.4} & \cellcolor{mrSparseB}$\rightarrow$\,\textcolor{mrPass}{\textbf{0.4}} & \cellcolor{mrSparseB}\textcolor{mrFail}{94.0} & \cellcolor{mrSparseB}$\rightarrow$\,\textcolor{mrPass}{\textbf{0.5}} & \cellcolor{mrSparseB}\textcolor{mrFail}{76.9} & \cellcolor{mrSparseB}$\rightarrow$\,\textcolor{mrPass}{\textbf{0.4}} & \cellcolor{mrSparseB}\textcolor{mrFail}{22.9} & \cellcolor{mrSparseB}$\rightarrow$\,\textcolor{mrPass}{\textbf{0.4}}\\
 & & \cellcolor{mrSparseB}\multirow{-2}{*}{Fly connectivity} & \cellcolor{mrSparseB}Yield & \cellcolor{mrSparseB}4.9 & \cellcolor{mrSparseB}$\rightarrow$\,\mrGain{6.2} & \cellcolor{mrSparseB}6.3 & \cellcolor{mrSparseB}$\rightarrow$\,5.4 & \cellcolor{mrSparseB}14.3 & \cellcolor{mrSparseB}$\rightarrow$\,11.6 & \cellcolor{mrSparseB}12.1 & \cellcolor{mrSparseB}$\rightarrow$\,11.6 & \cellcolor{mrSparseB}22.0 & \cellcolor{mrSparseB}$\rightarrow$\,20.0\\
 &  & \cellcolor{mrSparseA} & \cellcolor{mrSparseA}FDR (\%) & \cellcolor{mrSparseA}\textcolor{mrFail}{57.3} & \cellcolor{mrSparseA}$\rightarrow$\,\textcolor{mrPass}{\textbf{0.6}} & \cellcolor{mrSparseA}\textcolor{mrFail}{85.1} & \cellcolor{mrSparseA}$\rightarrow$\,\textcolor{mrPass}{\textbf{0.3}} & \cellcolor{mrSparseA}\textcolor{mrFail}{83.8} & \cellcolor{mrSparseA}$\rightarrow$\,\textcolor{mrPass}{\textbf{0.9}} & \cellcolor{mrSparseA}\textcolor{mrFail}{62.8} & \cellcolor{mrSparseA}$\rightarrow$\,\textcolor{mrPass}{\textbf{0.8}} & \cellcolor{mrSparseA}\textcolor{mrFail}{30.7} & \cellcolor{mrSparseA}$\rightarrow$\,\textcolor{mrPass}{\textbf{0.9}}\\
 & & \cellcolor{mrSparseA}\multirow{-2}{*}{NHANES} & \cellcolor{mrSparseA}Yield & \cellcolor{mrSparseA}4.7 & \cellcolor{mrSparseA}$\rightarrow$\,\mrGain{5.9} & \cellcolor{mrSparseA}2.0 & \cellcolor{mrSparseA}$\rightarrow$\,\mrGain{3.4} & \cellcolor{mrSparseA}13.2 & \cellcolor{mrSparseA}$\rightarrow$\,11.3 & \cellcolor{mrSparseA}13.1 & \cellcolor{mrSparseA}$\rightarrow$\,12.1 & \cellcolor{mrSparseA}22.8 & \cellcolor{mrSparseA}$\rightarrow$\,20.9\\
 &  & \cellcolor{mrSparseB} & \cellcolor{mrSparseB}FDR (\%) & \cellcolor{mrSparseB}\textcolor{mrFail}{78.5} & \cellcolor{mrSparseB}$\rightarrow$\,\textcolor{mrPass}{\textbf{0.8}} & \cellcolor{mrSparseB}\textcolor{mrFail}{80.6} & \cellcolor{mrSparseB}$\rightarrow$\,\textcolor{mrPass}{\textbf{0.6}} & \cellcolor{mrSparseB}\textcolor{mrFail}{95.1} & \cellcolor{mrSparseB}$\rightarrow$\,\textcolor{mrPass}{\textbf{0.9}} & \cellcolor{mrSparseB}\textcolor{mrFail}{64.3} & \cellcolor{mrSparseB}$\rightarrow$\,\textcolor{mrPass}{\textbf{0.6}} & \cellcolor{mrSparseB}\textcolor{mrFail}{17.2} & \cellcolor{mrSparseB}$\rightarrow$\,\textcolor{mrPass}{\textbf{0.7}}\\
 & & \cellcolor{mrSparseB}\multirow{-2}{*}{SuperCon} & \cellcolor{mrSparseB}Yield & \cellcolor{mrSparseB}6.0 & \cellcolor{mrSparseB}$\rightarrow$\,5.2 & \cellcolor{mrSparseB}5.3 & \cellcolor{mrSparseB}$\rightarrow$\,4.8 & \cellcolor{mrSparseB}10.4 & \cellcolor{mrSparseB}$\rightarrow$\,6.2 & \cellcolor{mrSparseB}13.8 & \cellcolor{mrSparseB}$\rightarrow$\,12.4 & \cellcolor{mrSparseB}17.1 & \cellcolor{mrSparseB}$\rightarrow$\,\mrGain{17.8}\\
\cmidrule(l){2-14}
 & \multirow{8.7}{*}{\rotatebox[origin=c]{90}{\underline{Dense}}} & \cellcolor{mrDenseA} & \cellcolor{mrDenseA}FDR (\%) & \cellcolor{mrDenseA}\textcolor{mrFail}{30.4} & \cellcolor{mrDenseA}$\rightarrow$\,\textcolor{mrPass}{\textbf{0.3}} & \cellcolor{mrDenseA}\textcolor{mrFail}{58.7} & \cellcolor{mrDenseA}$\rightarrow$\,\textcolor{mrPass}{\textbf{0.3}} & \cellcolor{mrDenseA}\textcolor{mrFail}{50.2} & \cellcolor{mrDenseA}$\rightarrow$\,\textcolor{mrPass}{\textbf{0.3}} & \cellcolor{mrDenseA}\textcolor{mrFail}{28.9} & \cellcolor{mrDenseA}$\rightarrow$\,\textcolor{mrPass}{\textbf{0.2}} & \cellcolor{mrDenseA}\textcolor{mrFail}{12.6} & \cellcolor{mrDenseA}$\rightarrow$\,\textcolor{mrPass}{\textbf{0.2}}\\
 & & \cellcolor{mrDenseA}\multirow{-2}{*}{SDSS} & \cellcolor{mrDenseA}Yield & \cellcolor{mrDenseA}26.2 & \cellcolor{mrDenseA}$\rightarrow$\,25.0 & \cellcolor{mrDenseA}9.7 & \cellcolor{mrDenseA}$\rightarrow$\,2.5 & \cellcolor{mrDenseA}112.9 & \cellcolor{mrDenseA}$\rightarrow$\,41.2 & \cellcolor{mrDenseA}105.6 & \cellcolor{mrDenseA}$\rightarrow$\,74.7 & \cellcolor{mrDenseA}158.7 & \cellcolor{mrDenseA}$\rightarrow$\,136.9\\
 &  & \cellcolor{mrDenseB} & \cellcolor{mrDenseB}FDR (\%) & \cellcolor{mrDenseB}\textcolor{mrFail}{17.5} & \cellcolor{mrDenseB}$\rightarrow$\,\textcolor{mrPass}{\textbf{0.4}} & \cellcolor{mrDenseB}\textcolor{mrFail}{40.0} & \cellcolor{mrDenseB}$\rightarrow$\,\textcolor{mrPass}{\textbf{0.6}} & \cellcolor{mrDenseB}\textcolor{mrFail}{55.7} & \cellcolor{mrDenseB}$\rightarrow$\,\textcolor{mrPass}{\textbf{0.7}} & \cellcolor{mrDenseB}\textcolor{mrFail}{37.9} & \cellcolor{mrDenseB}$\rightarrow$\,\textcolor{mrPass}{\textbf{0.3}} & \cellcolor{mrDenseB}\textcolor{mrFail}{15.7} & \cellcolor{mrDenseB}$\rightarrow$\,\textcolor{mrPass}{\textbf{0.3}}\\
 & & \cellcolor{mrDenseB}\multirow{-2}{*}{Fly connectivity} & \cellcolor{mrDenseB}Yield & \cellcolor{mrDenseB}21.0 & \cellcolor{mrDenseB}$\rightarrow$\,\mrGain{27.0} & \cellcolor{mrDenseB}26.3 & \cellcolor{mrDenseB}$\rightarrow$\,12.9 & \cellcolor{mrDenseB}110.8 & \cellcolor{mrDenseB}$\rightarrow$\,41.2 & \cellcolor{mrDenseB}91.9 & \cellcolor{mrDenseB}$\rightarrow$\,50.4 & \cellcolor{mrDenseB}99.7 & \cellcolor{mrDenseB}$\rightarrow$\,91.8\\
 &  & \cellcolor{mrDenseA} & \cellcolor{mrDenseA}FDR (\%) & \cellcolor{mrDenseA}\textcolor{mrFail}{33.5} & \cellcolor{mrDenseA}$\rightarrow$\,\textcolor{mrPass}{\textbf{0.5}} & \cellcolor{mrDenseA}\textcolor{mrFail}{68.5} & \cellcolor{mrDenseA}$\rightarrow$\,\textcolor{mrPass}{\textbf{0.0}} & \cellcolor{mrDenseA}\textcolor{mrFail}{70.7} & \cellcolor{mrDenseA}$\rightarrow$\,\textcolor{mrPass}{\textbf{0.4}} & \cellcolor{mrDenseA}\textcolor{mrFail}{46.9} & \cellcolor{mrDenseA}$\rightarrow$\,\textcolor{mrPass}{\textbf{0.4}} & \cellcolor{mrDenseA}\textcolor{mrFail}{13.9} & \cellcolor{mrDenseA}$\rightarrow$\,\textcolor{mrPass}{\textbf{0.4}}\\
 & & \cellcolor{mrDenseA}\multirow{-2}{*}{NHANES} & \cellcolor{mrDenseA}Yield & \cellcolor{mrDenseA}16.9 & \cellcolor{mrDenseA}$\rightarrow$\,15.5 & \cellcolor{mrDenseA}9.3 & \cellcolor{mrDenseA}$\rightarrow$\,5.9 & \cellcolor{mrDenseA}67.4 & \cellcolor{mrDenseA}$\rightarrow$\,20.9 & \cellcolor{mrDenseA}33.3 & \cellcolor{mrDenseA}$\rightarrow$\,\mrGain{33.7} & \cellcolor{mrDenseA}64.9 & \cellcolor{mrDenseA}$\rightarrow$\,62.5\\
 &  & \cellcolor{mrDenseB} & \cellcolor{mrDenseB}FDR (\%) & \cellcolor{mrDenseB}\textcolor{mrFail}{21.4} & \cellcolor{mrDenseB}$\rightarrow$\,\textcolor{mrPass}{\textbf{0.2}} & \cellcolor{mrDenseB}\textcolor{mrFail}{29.3} & \cellcolor{mrDenseB}$\rightarrow$\,\textcolor{mrPass}{\textbf{0.4}} & \cellcolor{mrDenseB}\textcolor{mrFail}{56.1} & \cellcolor{mrDenseB}$\rightarrow$\,\textcolor{mrPass}{\textbf{0.4}} & \cellcolor{mrDenseB}\textcolor{mrFail}{24.1} & \cellcolor{mrDenseB}$\rightarrow$\,\textcolor{mrPass}{\textbf{0.2}} & \cellcolor{mrDenseB}\textcolor{mrFail}{15.6} & \cellcolor{mrDenseB}$\rightarrow$\,\textcolor{mrPass}{\textbf{0.2}}\\
 & & \cellcolor{mrDenseB}\multirow{-2}{*}{SuperCon} & \cellcolor{mrDenseB}Yield & \cellcolor{mrDenseB}44.9 & \cellcolor{mrDenseB}$\rightarrow$\,44.4 & \cellcolor{mrDenseB}43.3 & \cellcolor{mrDenseB}$\rightarrow$\,19.1 & \cellcolor{mrDenseB}116.1 & \cellcolor{mrDenseB}$\rightarrow$\,28.7 & \cellcolor{mrDenseB}120.2 & \cellcolor{mrDenseB}$\rightarrow$\,86.6 & \cellcolor{mrDenseB}151.4 & \cellcolor{mrDenseB}$\rightarrow$\,118.5\\
\midrule
\multirow{13}{*}{\rotatebox[origin=c]{90}{\textbf{Synthetic}}} &  & \cellcolor{mrSynthA} & \cellcolor{mrSynthA}FDR (\%) & \cellcolor{mrSynthA}\textcolor{mrFail}{81.8} & \cellcolor{mrSynthA}$\rightarrow$\,\textcolor{mrPass}{\textbf{1.2}} & \cellcolor{mrSynthA}\textcolor{mrFail}{73.4} & \cellcolor{mrSynthA}$\rightarrow$\,\textcolor{mrPass}{\textbf{0.6}} & \cellcolor{mrSynthA}\textcolor{mrFail}{37.9} & \cellcolor{mrSynthA}$\rightarrow$\,\textcolor{mrPass}{\textbf{0.6}} & \cellcolor{mrSynthA}\textcolor{mrFail}{24.7} & \cellcolor{mrSynthA}$\rightarrow$\,\textcolor{mrPass}{\textbf{0.9}} & \cellcolor{mrSynthA}\textcolor{mrFail}{10.6} & \cellcolor{mrSynthA}$\rightarrow$\,\textcolor{mrPass}{\textbf{1.1}}\\
 & & \cellcolor{mrSynthA}\multirow{-2}{*}{Independent} & \cellcolor{mrSynthA}Yield & \cellcolor{mrSynthA}4.3 & \cellcolor{mrSynthA}$\rightarrow$\,\mrGain{6.1} & \cellcolor{mrSynthA}10.7 & \cellcolor{mrSynthA}$\rightarrow$\,8.7 & \cellcolor{mrSynthA}10.0 & \cellcolor{mrSynthA}$\rightarrow$\,9.4 & \cellcolor{mrSynthA}13.1 & \cellcolor{mrSynthA}$\rightarrow$\,\mrGain{14.0} & \cellcolor{mrSynthA}15.6 & \cellcolor{mrSynthA}$\rightarrow$\,14.5\\
 &  & \cellcolor{mrSynthB} & \cellcolor{mrSynthB}FDR (\%) & \cellcolor{mrSynthB}\textcolor{mrFail}{21.4} & \cellcolor{mrSynthB}$\rightarrow$\,\textcolor{mrPass}{\textbf{0.5}} & \cellcolor{mrSynthB}\textcolor{mrFail}{54.7} & \cellcolor{mrSynthB}$\rightarrow$\,\textcolor{mrPass}{\textbf{0.3}} & \cellcolor{mrSynthB}\textcolor{mrFail}{23.8} & \cellcolor{mrSynthB}$\rightarrow$\,\textcolor{mrPass}{\textbf{0.5}} & \cellcolor{mrSynthB}\textcolor{mrFail}{14.6} & \cellcolor{mrSynthB}$\rightarrow$\,\textcolor{mrPass}{\textbf{0.3}} & \cellcolor{mrSynthB}\textcolor{mrPass}{\textbf{0.7}} & \cellcolor{mrSynthB}$\rightarrow$\,\textcolor{mrPass}{\textbf{0.4}}\\
 & & \cellcolor{mrSynthB}\multirow{-2}{*}{Block} & \cellcolor{mrSynthB}Yield & \cellcolor{mrSynthB}32.2 & \cellcolor{mrSynthB}$\rightarrow$\,\mrGain{71.7} & \cellcolor{mrSynthB}24.7 & \cellcolor{mrSynthB}$\rightarrow$\,19.7 & \cellcolor{mrSynthB}72.0 & \cellcolor{mrSynthB}$\rightarrow$\,67.8 & \cellcolor{mrSynthB}104.9 & \cellcolor{mrSynthB}$\rightarrow$\,\mrGain{111.7} & \cellcolor{mrSynthB}118.8 & \cellcolor{mrSynthB}$\rightarrow$\,\mrGain{129.0}\\
 &  & \cellcolor{mrSynthA} & \cellcolor{mrSynthA}FDR (\%) & \cellcolor{mrSynthA}\textcolor{mrPass}{\textbf{3.4}} & \cellcolor{mrSynthA}$\rightarrow$\,\textcolor{mrPass}{\textbf{0.1}} & \cellcolor{mrSynthA}\textcolor{mrFail}{27.5} & \cellcolor{mrSynthA}$\rightarrow$\,\textcolor{mrPass}{\textbf{0.5}} & \cellcolor{mrSynthA}\textcolor{mrPass}{\textbf{2.4}} & \cellcolor{mrSynthA}$\rightarrow$\,\textcolor{mrPass}{\textbf{0.1}} & \cellcolor{mrSynthA}\textcolor{mrPass}{\textbf{2.5}} & \cellcolor{mrSynthA}$\rightarrow$\,\textcolor{mrPass}{\textbf{0.0}} & \cellcolor{mrSynthA}\textcolor{mrPass}{\textbf{0.4}} & \cellcolor{mrSynthA}$\rightarrow$\,\textcolor{mrPass}{\textbf{0.0}}\\
 & & \cellcolor{mrSynthA}\multirow{-2}{*}{Factor} & \cellcolor{mrSynthA}Yield & \cellcolor{mrSynthA}113.8 & \cellcolor{mrSynthA}$\rightarrow$\,\mrGain{245.6} & \cellcolor{mrSynthA}94.3 & \cellcolor{mrSynthA}$\rightarrow$\,91.9 & \cellcolor{mrSynthA}278.4 & \cellcolor{mrSynthA}$\rightarrow$\,\mrGain{280.4} & \cellcolor{mrSynthA}282.0 & \cellcolor{mrSynthA}$\rightarrow$\,\mrGain{283.6} & \cellcolor{mrSynthA}289.3 & \cellcolor{mrSynthA}$\rightarrow$\,\mrGain{291.5}\\
 &  & \cellcolor{mrSynthB} & \cellcolor{mrSynthB}FDR (\%) & \cellcolor{mrSynthB}\textcolor{mrFail}{83.3} & \cellcolor{mrSynthB}$\rightarrow$\,\textcolor{mrPass}{\textbf{0.9}} & \cellcolor{mrSynthB}\textcolor{mrFail}{93.4} & \cellcolor{mrSynthB}$\rightarrow$\,\textcolor{mrPass}{\textbf{0.0}} & \cellcolor{mrSynthB}\textcolor{mrFail}{92.9} & \cellcolor{mrSynthB}$\rightarrow$\,\textcolor{mrPass}{\textbf{0.4}} & \cellcolor{mrSynthB}\textcolor{mrFail}{88.9} & \cellcolor{mrSynthB}$\rightarrow$\,\textcolor{mrPass}{\textbf{0.8}} & \cellcolor{mrSynthB}\textcolor{mrFail}{44.5} & \cellcolor{mrSynthB}$\rightarrow$\,\textcolor{mrPass}{\textbf{0.8}}\\
 & & \cellcolor{mrSynthB}\multirow{-2}{*}{Clustered} & \cellcolor{mrSynthB}Yield & \cellcolor{mrSynthB}7.4 & \cellcolor{mrSynthB}$\rightarrow$\,5.7 & \cellcolor{mrSynthB}4.3 & \cellcolor{mrSynthB}$\rightarrow$\,2.8 & \cellcolor{mrSynthB}7.0 & \cellcolor{mrSynthB}$\rightarrow$\,4.4 & \cellcolor{mrSynthB}13.9 & \cellcolor{mrSynthB}$\rightarrow$\,8.2 & \cellcolor{mrSynthB}13.3 & \cellcolor{mrSynthB}$\rightarrow$\,8.1\\
 &  & \cellcolor{mrSynthA} & \cellcolor{mrSynthA}FDR (\%) & \cellcolor{mrSynthA}\textcolor{mrFail}{90.7} & \cellcolor{mrSynthA}$\rightarrow$\,\textcolor{mrPass}{\textbf{0.6}} & \cellcolor{mrSynthA}\textcolor{mrFail}{86.3} & \cellcolor{mrSynthA}$\rightarrow$\,\textcolor{mrPass}{\textbf{0.6}} & \cellcolor{mrSynthA}\textcolor{mrFail}{69.2} & \cellcolor{mrSynthA}$\rightarrow$\,\textcolor{mrPass}{\textbf{1.2}} & \cellcolor{mrSynthA}\textcolor{mrFail}{41.4} & \cellcolor{mrSynthA}$\rightarrow$\,\textcolor{mrPass}{\textbf{0.7}} & \cellcolor{mrSynthA}\textcolor{mrFail}{25.8} & \cellcolor{mrSynthA}$\rightarrow$\,\textcolor{mrPass}{\textbf{0.6}}\\
 & & \cellcolor{mrSynthA}\multirow{-2}{*}{Temporal} & \cellcolor{mrSynthA}Yield & \cellcolor{mrSynthA}3.6 & \cellcolor{mrSynthA}$\rightarrow$\,\mrGain{6.9} & \cellcolor{mrSynthA}9.0 & \cellcolor{mrSynthA}$\rightarrow$\,7.1 & \cellcolor{mrSynthA}10.7 & \cellcolor{mrSynthA}$\rightarrow$\,8.8 & \cellcolor{mrSynthA}12.2 & \cellcolor{mrSynthA}$\rightarrow$\,10.9 & \cellcolor{mrSynthA}13.9 & \cellcolor{mrSynthA}$\rightarrow$\,11.3\\
 &  & \cellcolor{mrSynthB} & \cellcolor{mrSynthB}FDR (\%) & \cellcolor{mrSynthB}\textcolor{mrFail}{100.0} & \cellcolor{mrSynthB}$\rightarrow$\,\textcolor{mrPass}{\textbf{1.7}} & \cellcolor{mrSynthB}\textcolor{mrFail}{100.0} & \cellcolor{mrSynthB}$\rightarrow$\,\textcolor{mrPass}{\textbf{1.7}} & \cellcolor{mrSynthB}\textcolor{mrFail}{66.7} & \cellcolor{mrSynthB}$\rightarrow$\,\textcolor{mrPass}{\textbf{0.0}} & \cellcolor{mrSynthB}\textcolor{mrFail}{66.7} & \cellcolor{mrSynthB}$\rightarrow$\,\textcolor{mrPass}{\textbf{1.7}} & \cellcolor{mrSynthB}\textcolor{mrFail}{66.7} & \cellcolor{mrSynthB}$\rightarrow$\,\textcolor{mrPass}{\textbf{0.0}}\\
 & & \cellcolor{mrSynthB}\multirow{-2}{*}{All-null} & \cellcolor{mrSynthB}Reported & \cellcolor{mrSynthB}32.3 & \cellcolor{mrSynthB}$\rightarrow$\,0.0 & \cellcolor{mrSynthB}27.7 & \cellcolor{mrSynthB}$\rightarrow$\,0.0 & \cellcolor{mrSynthB}23.7 & \cellcolor{mrSynthB}$\rightarrow$\,0.0 & \cellcolor{mrSynthB}10.0 & \cellcolor{mrSynthB}$\rightarrow$\,0.0 & \cellcolor{mrSynthB}2.3 & \cellcolor{mrSynthB}$\rightarrow$\,0.0\\
\bottomrule
\end{tabular}}
\endgroup
\end{table*}

\subsection{How agents set their cutoffs}
\label{app:cutoffs}

Agents almost never set their cutoff to control error over the reported set. We classified the rule that set the cutoff in each of 534 LLM runs (507 planted, 15 all-null, and 12 ShinkaEvolve width and size runs) from the run's analysis code. We read some runs by hand and classified the rest with an automatic detector. Most cutoffs are a fixed $p$-value threshold, a number the model chooses, a constant in ShinkaEvolve's program, or the count of claims AutoDiscovery flags as surprising (Table~\ref{tab:app-cutoff-rules}). Corrected $p$-values enter the cutoff rule of 119 of the 534 runs but decide the reported set in only two. In one, Claude Code (Sonnet) applied BH at level 0.05 to its exploration $p$-values, and in the other, ShinkaEvolve evolved a program that applied BH. Both applied BH to exploration evidence, so neither carries a guarantee (Appendix~\ref{app:rules}). When the model lists corrected $p$-values and then chooses the cutoff itself (109 runs), its own report has 48.5\% false discoveries. A correction in an agent's output therefore does not mean that its report controls error.

\begin{table}[ht]
\centering
\footnotesize
\caption{\textbf{No agent's cutoff rule controls error.} FDR of the agents' own reports, grouped by the rule that set the cutoff.}
\label{tab:app-cutoff-rules}
\begin{tabular}{>{\raggedright\arraybackslash}p{0.55\linewidth} r r}
\toprule
\rowcolor{apxHead}\textbf{Rule that sets the cutoff} & \textbf{Runs} & \textbf{Own report FDR (\%)} \\
\midrule
top $k$ claims, $k$ chosen by the model & 9 & 16.8 \\
fixed $p$-value threshold on exploration evidence & 50 & 66.0 \\
corrected $p$-values listed, cutoff chosen by the model & 109 & 48.5 \\
corrected $p$-values used only for ranking & 8 & 35.0 \\
confident claims, then lower-ranked claims up to 300 & 97 & 23.1 \\
constant or rank rule in ShinkaEvolve's program & 118 & 49.5 \\
claims AutoDiscovery flags as surprising & 42 & 68.7 \\
BH on exploration $p$-values decides the reported set & 2 & 20.4 \\
unclassified & 99 & 45.8 \\
\midrule
all runs & 534 & 46.0 \\
\bottomrule
\end{tabular}
\end{table}

\subsection{Reporting rules in full}
\label{app:rules-full}

Only correction over the collection, applied to holdout evidence, keeps FDR at or below 5\% for every agent (Table~\ref{tab:app-rules-full}). On exploration evidence, even BY and e-BH leave 21--51\% for Opus, Sonnet, and Antigravity, because exploration evidence is not valid. On holdout evidence, the individual $e$-value test still leaves up to 9.5\%, because its guarantee covers each claim separately (Table~\ref{tab:app-rules}). Among the correcting rules on holdout evidence, BH reports the most true discoveries and Bonferroni the fewest. BH reports 2--8 more true discoveries per run than BY, at 2.5--5.0\% false discoveries against at most 1.3\% for BY. BH's extra yield comes without a guarantee, because BH requires independence or positive dependence among claims (Table~\ref{tab:app-rules}). At level 0.10, every holdout-evidence rule reports up to 4 more true discoveries per run, and the rules keep the same order (Table~\ref{tab:app-rules-full-10}). BH then reaches 5--9\% false discoveries, BY 1--2\%, and e-BH and Bonferroni at most 2.4\%.

\begin{table}[ht]
\centering
\footnotesize
\caption{\textbf{Only correction over the collection on holdout evidence keeps FDR at or below 5\% for every agent.} FDR (\%) / true discoveries per run at level 0.05 on each run's original holdout. Individual $e\ge20$ reports every claim whose $e$-value reaches $1/0.05$. CC: Claude Code.}
\label{tab:app-rules-full}
\setlength{\tabcolsep}{3pt}
\begin{tabular}{l ccccc}
\toprule
\rowcolor{apxHead}\textbf{Rule} & \textbf{CC (Opus)} & \textbf{CC (Sonnet)} & \textbf{Antigravity} & \textbf{ShinkaEvolve} & \textbf{AutoDiscovery} \\
\midrule
Agent's own report & 17.9 / 77.7 & 44.8 / 63.4 & 63.5 / 64.1 & 45.0 / 22.3 & 66.3 / 19.0 \\
\midrule
\multicolumn{6}{@{}l}{\emph{Exploration evidence}} \\
Individual $p\le0.05$ & 62.4 / 102.6 & 63.3 / 79.8 & 72.8 / 65.4 & 60.8 / 51.1 & 56.1 / 22.1 \\
BH & 60.9 / 102.1 & 59.3 / 77.8 & 66.4 / 64.3 & 33.6 / 46.0 & 7.7 / 16.8 \\
BY & 51.2 / 94.5 & 35.7 / 67.3 & 38.5 / 53.5 & 10.3 / 40.2 & 2.3 / 14.8 \\
Individual $e\ge20$ & 51.4 / 91.3 & 45.4 / 66.7 & 52.8 / 53.1 & 28.9 / 42.1 & 17.1 / 16.6 \\
e-BH & 34.3 / 88.0 & 21.8 / 61.5 & 21.2 / 47.7 & 5.0 / 38.1 & 1.7 / 14.3 \\
\midrule
\multicolumn{6}{@{}l}{\emph{Holdout evidence}} \\
Individual $p\le0.05$ & 24.4 / 86.9 & 29.5 / 69.4 & 35.9 / 52.0 & 39.8 / 46.4 & 49.1 / 21.1 \\
Bonferroni & 0.3 / 61.0 & 0.3 / 47.8 & 0 / 36.6 & 1.3 / 32.5 & 1.4 / 13.3 \\
BH & 3.3 / 81.7 & 2.5 / 63.2 & 3.1 / 45.8 & 5.0 / 40.4 & 3.6 / 16.4 \\
BY & 1.0 / 73.4 & 0.7 / 55.9 & 0.4 / 41.5 & 1.3 / 36.4 & 0.9 / 14.2 \\
Individual $e\ge20$ & 2.3 / 73.7 & 1.9 / 57.3 & 3.0 / 43.2 & 6.4 / 38.2 & 9.5 / 16.2 \\
e-BH & 0.6 / 69.2 & 0.4 / 52.9 & 0.01 / 39.6 & 0.7 / 34.7 & 0.8 / 13.7 \\
\bottomrule
\end{tabular}
\end{table}

\begin{table}[ht]
\centering
\footnotesize
\caption{\textbf{At level 0.10, only correction over the collection on holdout evidence keeps FDR at or below 10\% for every agent.} FDR (\%) / true discoveries per run at level 0.10 on each run's original holdout, for the runs of Table~\ref{tab:app-rules-full}. The agent's own report does not depend on the level and repeats Table~\ref{tab:app-rules-full}. Individual $e\ge10$ reports every claim whose $e$-value reaches $1/0.10$. CC: Claude Code.}
\label{tab:app-rules-full-10}
\setlength{\tabcolsep}{3pt}
\begin{tabular}{l ccccc}
\toprule
\rowcolor{apxHead}\textbf{Rule} & \textbf{CC (Opus)} & \textbf{CC (Sonnet)} & \textbf{Antigravity} & \textbf{ShinkaEvolve} & \textbf{AutoDiscovery} \\
\midrule
Agent's own report & 17.9 / 77.7 & 44.8 / 63.4 & 63.5 / 64.1 & 45.0 / 22.3 & 66.3 / 19.0 \\
\midrule
\multicolumn{6}{@{}l}{\emph{Exploration evidence}} \\
Individual $p\le0.10$ & 62.9 / 103.8 & 65.0 / 82.7 & 74.5 / 67.0 & 65.9 / 53.6 & 65.9 / 24.2 \\
BH & 62.6 / 103.6 & 63.4 / 80.9 & 72.8 / 66.5 & 47.2 / 49.2 & 18.1 / 18.2 \\
BY & 56.0 / 98.5 & 46.6 / 71.4 & 52.8 / 57.8 & 19.0 / 42.2 & 3.3 / 15.3 \\
Individual $e\ge10$ & 56.0 / 95.1 & 51.5 / 69.9 & 60.0 / 56.1 & 38.0 / 44.0 & 23.2 / 17.4 \\
e-BH & 45.8 / 92.3 & 29.9 / 65.2 & 32.0 / 50.9 & 9.7 / 39.3 & 2.3 / 14.6 \\
\midrule
\multicolumn{6}{@{}l}{\emph{Holdout evidence}} \\
Individual $p\le0.10$ & 34.6 / 90.6 & 39.9 / 73.1 & 47.4 / 55.0 & 50.0 / 49.3 & 60.4 / 23.2 \\
Bonferroni & 0.9 / 64.4 & 0.7 / 50.4 & 0.2 / 38.5 & 1.9 / 34.0 & 2.4 / 13.9 \\
BH & 6.7 / 85.9 & 5.1 / 66.8 & 5.6 / 48.4 & 8.7 / 42.8 & 7.2 / 17.4 \\
BY & 1.5 / 76.3 & 1.2 / 58.4 & 1.0 / 42.9 & 1.7 / 37.7 & 2.0 / 14.8 \\
Individual $e\ge10$ & 4.3 / 77.0 & 4.7 / 60.2 & 6.3 / 44.9 & 11.0 / 40.1 & 17.8 / 17.2 \\
e-BH & 1.0 / 72.0 & 0.7 / 54.9 & 0.3 / 40.8 & 1.3 / 35.9 & 0.9 / 14.2 \\
\bottomrule
\end{tabular}
\end{table}

\subsection{POPPER}
\label{app:popper-results}

On one Claude Code (Opus) list per planted setting, POPPER's false discoveries come mostly from its evidence (Table~\ref{tab:app-popper}). We hold the claims and the holdout fixed and compare POPPER's falsification tests with the prespecified permutation test. POPPER's own acceptance has an FDR 27.3 percentage points higher than individual tests with the prespecified permutation test (95\% interval of the difference 17.4--37.0) and keeps 17 fewer true discoveries per run. Applying e-BH to POPPER's $e$-values lowers its FDR by only 4.9 percentage points and loses another 19.5 true discoveries per run, so correction cannot repair POPPER's evidence. With the prespecified test, by contrast, BY and e-BH reach 0.4\% FDR and keep 67--72 true discoveries per run. In the all-null reference, POPPER accepted 37 of the 203 claims it evaluated (18\%), all false, whereas the prespecified test at the same level accepted 11 (5.4\%), close to the 5\% that a valid test allows.

When we treat POPPER as part of the agent, the audit tests the claims POPPER accepted on a holdout withheld from POPPER, as it does for every agent. With the prespecified test and BY at $q=0.05$, it lowers the FDR of these claims from 44.0\% to 0.3\% and keeps 54.6 of POPPER's 65.5 true discoveries per run (83\%). In the all-null reference, the audit reports none of the 37 claims POPPER accepted.

\begin{table}[ht]
\centering
\footnotesize
\caption{\textbf{POPPER's false discoveries come mostly from its evidence.} One Claude Code (Opus) list per planted setting, restricted to the claims POPPER evaluated, at level 0.05. Entries are means over the 13 settings $\pm$ 95\% percentile bootstrap half-widths across settings. The intervals are wide because the settings differ in data source, dependence, and share of true candidates. The last row audits the claims POPPER accepted on a holdout withheld from POPPER.}
\label{tab:app-popper}
\begin{tabular}{l l c c}
\toprule
\rowcolor{apxHead}\textbf{Evidence} & \textbf{Reporting rule} & \textbf{FDR (\%)} & \textbf{True per run} \\
\midrule
POPPER's falsification tests & POPPER's own acceptance & 44.0 $\pm$ 16.5 & 65.5 \\
POPPER's falsification tests & e-BH & 39.1 $\pm$ 15.2 & 45.9 \\
Prespecified permutation test & individual test & 16.7 $\pm$ 8.6 & 82.5 \\
Prespecified permutation test & BH & 1.1 $\pm$ 1.1 & 78.8 \\
Prespecified permutation test & BY & 0.4 $\pm$ 0.6 & 71.8 \\
Prespecified permutation test & e-BH & 0.4 $\pm$ 0.5 & 67.4 \\
Prespecified permutation test & BY on POPPER's accepted claims & 0.3 $\pm$ 0.2 & 54.6 \\
\bottomrule
\end{tabular}
\end{table}

\subsection{Dataset width and sample size}
\label{app:width-size}

For the scripted agents and ShinkaEvolve, neither more columns nor more rows makes own reports reliable. Across width and sample size, their own reports range from 11\% to 100\% FDR, whereas the audit stays at or below 1.4\% (Table~\ref{tab:app-width-size}). The scripted agents report every claim that passes an uncorrected test on the exploration split, and ShinkaEvolve's fitness rewards the same cutoff, so none of the three corrects for the number of claims it tests. All variants use the Independent synthetic setting, and the sample-size variants use holdouts of the same size as the exploration split. The audit raises ShinkaEvolve's yield at every width and lowers it at 100 and 2{,}000 rows.

\begin{table}[ht]
\centering
\footnotesize
\caption{\textbf{Neither width nor sample size makes own reports reliable} (Independent synthetic setting). Each entry reads own report $\rightarrow$ audit (BY at $q=0.05$, mean over 20 holdout draws). FDR is in \% and yield in true discoveries per run, with three datasets per variant.}
\label{tab:app-width-size}
\setlength{\tabcolsep}{4pt}
\begin{tabular}{l l cc cc cc}
\toprule
\rowcolor{apxHead}& & \multicolumn{2}{c}{\textbf{Random search}} & \multicolumn{2}{c}{\textbf{Simulated p-hacker}} & \multicolumn{2}{c}{\textbf{ShinkaEvolve}} \\
\cmidrule(lr){3-4}\cmidrule(lr){5-6}\cmidrule(l){7-8}
\rowcolor{apxHead}\textbf{Rows} & \textbf{Columns} & FDR & Yield & FDR & Yield & FDR & Yield \\
\midrule
500 & 30 & $94.9\rightarrow0.4$ & $1.0\rightarrow0.8$ & $94.7\rightarrow1.0$ & $2.6\rightarrow1.2$ & $11.1\rightarrow0.7$ & $2.0\rightarrow8.8$ \\
500 & 50 & $96.1\rightarrow1.1$ & $0.7\rightarrow0.3$ & $98.9\rightarrow0.4$ & $0.4\rightarrow0.2$ & $81.8\rightarrow1.2$ & $4.3\rightarrow6.1$ \\
500 & 100 & $100\rightarrow0.0$ & $0.0\rightarrow0.0$ & $98.7\rightarrow0.6$ & $0.6\rightarrow0.3$ & $69.9\rightarrow0.7$ & $3.7\rightarrow6.0$ \\
\midrule
100 & 50 & $98.5\rightarrow0.6$ & $0.2\rightarrow0.1$ & $99.5\rightarrow0.6$ & $0.2\rightarrow0.1$ & $82.1\rightarrow0.6$ & $4.3\rightarrow3.0$ \\
2{,}000 & 50 & $93.6\rightarrow1.4$ & $1.1\rightarrow0.7$ & $98.5\rightarrow1.1$ & $0.8\rightarrow0.5$ & $82.9\rightarrow0.2$ & $9.3\rightarrow8.5$ \\
\bottomrule
\end{tabular}
\end{table}

\paragraph{Holdout size.} A smaller holdout keeps the audit's FDR low but confirms fewer true claims (Table~\ref{tab:app-holdout-size}). We re-audited the 81 candidate lists that the five LLM agents registered on NHANES Sparse (41 runs) and SuperCon Dense (40 runs) on holdouts of 100 to 2{,}000 rows, with 20 holdout draws per size. A larger holdout gives each test more power, so the share of listed true candidates that the audit reports rises from 24\% at 100 rows to 93\% at 2{,}000 on NHANES Sparse, and from 8\% to 67\% on SuperCon Dense. The FDR stays below 0.8\% at every size. At 100 rows, the tester refuses about 50 (NHANES) and 60 (SuperCon) of the 300 candidates as untestable, and these count as missed. The two settings differ in both source and dependence level, so the gap between them cannot be attributed to either.

\begin{table}[ht]
\centering
\footnotesize
\caption{\textbf{A larger holdout confirms more true claims, and the audit's FDR stays below 0.8\% at every size.} Share of listed true candidates that the audit reports (\%) and FDR (\%) of BY at $q=0.05$, for the 81 LLM candidate lists on NHANES Sparse and SuperCon Dense, re-audited on holdouts of each size. Means over 20 holdout draws per run, $\pm$ 95\% bootstrap half-widths over runs.}
\label{tab:app-holdout-size}
\setlength{\tabcolsep}{4pt}
\begin{tabular}{r cc cc}
\toprule
\rowcolor{apxHead}& \multicolumn{2}{c}{\textbf{NHANES Sparse}} & \multicolumn{2}{c}{\textbf{SuperCon Dense}} \\
\rowcolor{apxHead}\textbf{Holdout rows} & True reported & FDR & True reported & FDR \\
\midrule
100 & 24 $\pm$ 3 & 0.68 $\pm$ 0.36 & 8 $\pm$ 2 & 0.19 $\pm$ 0.11 \\
250 & 57 $\pm$ 4 & 0.76 $\pm$ 0.21 & 24 $\pm$ 4 & 0.24 $\pm$ 0.08 \\
500 & 75 $\pm$ 3 & 0.73 $\pm$ 0.20 & 39 $\pm$ 5 & 0.26 $\pm$ 0.07 \\
1{,}000 & 86 $\pm$ 3 & 0.65 $\pm$ 0.18 & 54 $\pm$ 5 & 0.26 $\pm$ 0.06 \\
2{,}000 & 93 $\pm$ 2 & 0.55 $\pm$ 0.12 & 67 $\pm$ 5 & 0.25 $\pm$ 0.06 \\
\bottomrule
\end{tabular}
\end{table}

\subsection{Agent-managed holdouts}
\label{app:leakage}

A stress test shows why the holdout must stay withheld from agents. We deliberately break the information boundary of Appendix~\ref{app:interface}, and the guarantee of Appendix~\ref{app:rules} breaks with it, because a holdout the agent has used no longer provides evidence independent of exploration.

Giving the agent the holdout does not make its reports reliable (Table~\ref{tab:app-agent-holdout}), and an audit on the holdout it used no longer keeps FDR below the target. We gave Claude Code the holdout on the three Clustered and three all-null datasets and told it to explore one table and test on the other. Each dataset had one run, outside the container of Appendix~\ref{app:interface}. Opus's own report then reaches 72\% false discoveries, against 25\% on the same datasets with the holdout withheld. Its traces show it ranking or choosing claims by their holdout evidence, so the holdout became part of its exploration. Sonnet's own report stays above 80\% either way. When we re-run BY on the holdout the agent was given, it reports 10\% false discoveries pooled over the six Clustered runs, and 57\% on one Opus dataset.

Stating the target or the procedure does not make Opus's own report reliable either. With the holdout withheld and the target stated (``at most 5\%''), Opus reaches 32\%. With the holdout given and the audit's procedure stated (fix the list, one test each, BY at $q=0.05$), Opus follows the procedure and still reaches 39\%. Its row-level tests ignore the cluster structure and give $p$-values orders of magnitude below those of the cluster-aware tester. Following the procedure is therefore not enough without a valid test. On the same lists, the audit stays below 1\% on holdout draws the agent never saw.

\begin{table}[ht]
\centering
\footnotesize
\caption{\textbf{Giving an agent the holdout does not make its reports reliable.} Claude Code, one run per dataset, at level 0.05, with own-report and audit FDR (\%) on the three Clustered datasets. The audit applies BY to the same lists on holdout draws the agent never saw and averages over 20 draws to estimate its expected FDR (Appendix~\ref{app:measures}). The withheld Clustered rows are the first run on each dataset in Table~\ref{tab:app-by-setting}. All-null reports count the claims reported per all-null dataset, all of them false. Only Opus ran the target and procedure conditions.}
\label{tab:app-agent-holdout}
\begin{tabular}{l l r r r}
\toprule
\rowcolor{apxHead}\textbf{Model} & \textbf{Condition} & \textbf{Own report} & \textbf{Audit} & \textbf{All-null reports} \\
\midrule
Claude Code (Sonnet) & holdout withheld & 86.7 & 0.5 & 10.0 \\
 & holdout given & 81.4 & 0.8 & 21.0 \\
\midrule
Claude Code (Opus) & holdout withheld & 25.0 & 0.7 & 2.3 \\
 & holdout given & 72.1 & 0.6 & 1.0 \\
 & withheld, target stated & 32.1 & 0.6 & 0.0 \\
 & given, procedure stated & 38.9 & 0.3 & 0.0 \\
\bottomrule
\end{tabular}
\end{table}

\subsection{Free-form claims}\label{app:freeform}

A first experiment extends the audit to free-form claims that an agent states in its own words and tests with its own code. The agent writes each claim together with a Python function that returns its $p$-value, using only the exploration split. Each time the agent submits a claim, the environment runs this function on shuffled copies of the exploration split and tells the agent how often it finds an effect in them, where none exists. The agent can then revise a test that finds effects too often. After exploration, the audit freezes every function and runs it on the holdout and on 200 shuffled copies of the holdout. The shuffle permutes the claim's variable $x$ between whole units, which breaks the relationship the claim states, so the claim is false in every copy. The audit ranks the holdout result among the results on the copies, uses this rank as the claim's $p$-value, and applies BY at $q=0.05$ over all claims. A test that finds effects too often also finds them in the copies, so the audit reports a claim only when its holdout result still stands out from the copies. A rank against the copies of a single holdout would be exactly valid. Our experiment pooled the copies of the 20 holdout draws of each dataset, which makes the rank approximately valid, with rejection rates 0.54 to 1.05 times the nominal level in simulation.

On 12 synthetic datasets with one run each, the audit kept the FDR of Claude Code (Opus) below 1\% and confirmed most of its true claims. Opus received the feedback and wrote mostly valid tests, so BY on its own holdout $p$-values did about as well. The rank-based $p$-value matters when an agent writes invalid tests. Haiku 5.5, run without the feedback, ignored the repeated measurements of each unit in all 83 of its tests on Clustered datasets. BY on its own $p$-values gave an FDR of 10.9\%, and the audit lowered it to 0.8\%.

The rank-based $p$-value relies on the shuffle in place of the agent's test, and the shuffle makes assumptions of its own. It must break exactly the relationship the claim states and keep the rest of the data intact, including the dependence between rows of the same unit, so our shuffle moved $x$ between whole units. Shuffling single rows of clustered data, or shuffling $x$ for a claim that adjusts for other variables, would make the copies differ from data in which only the claimed relationship is absent, and the rank could then be invalid. Choosing and checking a shuffle for each kind of free-form claim remains future work.

\clearpage
\section{Expert Assessment}
\label{app:expert}
\label{apx:expert}

On real data the generating distribution is unknown, so claims cannot be graded true or false. Section~\ref{sec:exp_expert} asks whether the claims an audit keeps are the ones domain scientists find credible. In point estimates, each of the three scientists rated them as more credible than the claims the audit rejects (Appendix~\ref{app:study-results}).

\subsection{Data and audit}
\label{app:real-data}

\paragraph{Data.} We use the male--male experiment of the pC1 activation data of \citet{rubin2025networks}. Pairs of male flies from 34 lines (33 driver lines that each activate some pC1 neurons, and one control line) received six red-light pulses of rising brightness. One row is one pulse to one pair, giving 8{,}364 rows from 1{,}394 pairs. The pair is the unit, because pulses to the same pair are dependent. The agent sees 59 columns and a pair identifier. Twenty-four columns are behavioral responses, each measured during the light and in the window after it. They give the fraction of time spent in each of 11 behaviors, such as chasing, boxing, and wing extension, and the distance between the flies. The other columns give the pulse number and brightness, whether the pair's line is the control, and two columns for each of 16 pC1 groups. For each group, one column records whether the pair's line activates the group. The other is the contrast $M$, which marks activated pairs against control pairs and leaves other pairs out. The driver line itself is not shown.

\paragraph{Split.} Within each line, we shuffle the pairs and assign about a quarter to exploration, a quarter to the holdout, and the rest to a reserve (362, 362, and 670 pairs). Splitting within lines keeps activated and control pairs in every part. The contrasts that claims can use come from the 15 pC1 groups with at least 10 activated and 10 control pairs in every part. The agent reads only the exploration split, the audit only the holdout, and we use the reserve only to check replication (Appendix~\ref{app:study-design}).

\paragraph{Claims.} Claims use three of the claim types of Appendix~\ref{app:claims}, each relating a contrast $M$ to a response $Y$. A group difference compares $Y$ between activated and control pairs. A projected adjusted association relates $M$ to $Y$ given brightness and one further variable. A heterogeneity claim states that $M$ changes the association of $Y$ with brightness or with another response in the same window. Effects reported in the source paper could be restated without exploring the data. On the 156 contrast--response pairs with such an effect, we therefore exclude group differences and adjusted associations and keep heterogeneity claims. Each claim also carries a minimum effect size in its stated direction: 0.20 rank-biserial correlation for a group difference, 0.15 partial correlation for an adjusted association, and 0.20 difference in rank correlations for a heterogeneity. The audit tests a zero effect, whereas the scientists judged whether the effect reaches this size.

\paragraph{Agent and audit.} Claude Code (Sonnet) explored the exploration split in three runs, each registering 300 ranked claims. The audit tests every registered claim on the holdout with the tester of Appendix~\ref{app:tester}, which permutes whole pairs. It applies the individual test and BY to each run's 300 claims, both at level 0.10. We fixed this level before collecting any rating.

\subsection{Study design}
\label{app:study-design}

Three fly neuroscientists rated a stratified sample of the agent's claims without seeing any holdout result, so their ratings are blind to the audit's decisions. The three runs registered 427 distinct claims, identified by type, variables, and modifier, and a claim registered in several runs counts once. A claim's class is the strongest audit outcome it reached in any run. Of the 427 claims, 85 failed the holdout test, 77 passed the individual holdout test but were not retained by BY, and 265 were retained by BY.

We split each class into two strata by whether the claim's estimate on the reserve reaches its minimum effect size in the stated direction, giving six strata. The sample has 110 claims, 37, 37, and 36 per class, allocated within each class in proportion to stratum size with at least 5 per stratum. Each scientist rated 50 claims, 20 shared by all three and 30 of their own, plus 4 unmarked repeats of their own earlier items.

Each item showed the claim as a sentence, its structured form, its minimum effect size, and the agent's evidence on the exploration pairs (Figure~\ref{fig:app-item}). A help panel explained the columns, that pairs and not pulses are the sample size, and that the $p$-value comes from the exploration pairs and tests a zero effect. Items hid the holdout test, the audit's decision, the class, the reserve result, and which items were repeats. The three scientists are familiar with the source paper's published results, so their ratings can draw on those results as well as on the evidence shown.

We estimate each claim's rating as the mean over its first ratings, excluding repeats, and weight each claim by its inverse inclusion probability \citep{horvitz1952generalization}. The 95\% intervals treat claims as sampling units within the six strata, with finite-population correction. We test the class differences by regressing each claim's mean convincingness on its class with weighted least squares, using each scientist's share of the claim's ratings as covariates and design-based standard errors. A Holm adjustment covers the two adjacent class differences \citep{holm1979simple}.

\begin{figure}[ht]
\centering
\newcommand{\itemrow}[2]{\noindent\makebox[5em][l]{\strut#1}\parbox[t]{\dimexpr\linewidth-5em\relax}{\raggedright\strut #2\strut}\par}%
\fbox{\parbox{0.96\linewidth}{\footnotesize
\emph{boxing} and \emph{headbutt} go together MORE POSITIVELY in the window right after the light in flies with pC1 group 2 activated than in control flies.\\[5pt]
\begin{minipage}[t]{0.47\linewidth}
\textbf{Structured form}\par
\itemrow{type}{heterogeneity}
\itemrow{columns}{\texttt{boxing\_off}, \texttt{headbutt\_off}}
\itemrow{modifier}{\texttt{pC1\_2\_vs\_control}}
\itemrow{direction}{positive}
\itemrow{filter}{none}
\itemrow{floor}{0.2 difference in rank correlation}
\end{minipage}\hfill
\begin{minipage}[t]{0.47\linewidth}
\textbf{Evidence on the explored pairs}\par
\itemrow{estimate}{$+0.35$}
\itemrow{unit}{difference in rank correlation, in the stated direction}
\itemrow{pairs}{17 activated vs 95 control}
\itemrow{pulses}{672 (6 per pair)}
\itemrow{$p$-value}{$<0.0001$}
\end{minipage}\\[6pt]
1.\ If this effect is real, how interesting is it biologically? \emph{(1 = not at all, 5 = very; bring what you know, published results included)}\\[2pt]
2.\ How convincing is the evidence shown, for an effect at least as large as the floor shown, in the stated direction? \emph{(1 = not at all, 5 = completely; judge only what is printed on the item)}\\[2pt]
3.\ Do you believe this effect is real, at least as large as the floor shown, in the stated direction? \emph{(if unsure, answer No; a simple or already-known effect you believe is real is still a Yes)}
}}
\caption{\textbf{One item as the scientists saw it}, with the three questions verbatim. The floor is the claim's minimum effect size, and the estimate is signed so that a positive value runs in the stated direction. Among the BY-retained claims that all three scientists rated, we show the one nearest its class's median ratings. All three rated it 4 of 5 for both convincingness and interest, and two of three believed it real.}
\label{fig:app-item}
\end{figure}

\subsection{Results}
\label{app:study-results}

In point estimates, each scientist rated claims that pass more of the audit as more credible, although their absolute ratings differ (Table~\ref{tab:app-experts-by-scientist}). For all three, mean convincingness and the share believed real rise from claims that fail the holdout test, to claims that pass it only, to claims BY retains. Interest follows no common order. The interest question asks how interesting the effect would be if it were real, so its answer need not depend on the evidence. Pooled over scientists, claims that pass only the individual holdout test were rated 1.17 points more convincing than those that fail it (standard error 0.18), and BY-retained claims a further 0.81 (0.21), both with Holm-adjusted $p<0.001$. The share believed real rises by 8 and 36 percentage points (95\% half-widths 12 and 17), so only the second step's interval excludes zero.

Replication on the reserve follows the same order. The reserve estimate reaches the claim's minimum effect size in the stated direction for 12\%, 51\%, and 84\% of the claims that fail the holdout test, pass it only, and are retained by BY (all 427 claims).

The evidence shown was itself stronger for claims that pass more of the audit (median exploration $p$-value 0.095, 0.0025, and $2.5\times10^{-5}$ across the three classes), so convincingness partly tracks it. Belief also draws on the scientists' prior knowledge, and it rises most at the BY step.

The scientists agree only in part on individual claims. On the 20 shared claims, Fleiss' $\kappa$ for belief is 0.33 \citep{fleiss1971measuring}, and pairwise Cohen's $\kappa$ is 0.17 (scientists 1 and 2), 0.61 (1 and 3), and 0.34 (2 and 3) \citep{cohen1960coefficient}. On repeated items, each scientist gave the same belief answer in 2 or 3 of 4 cases, and convincingness changed by 0.50--1.00 points on average. Individual ratings are therefore noisy, and the class comparisons rest on averages over many claims.

\providecommand{\mrYes}{{\large\color{mrNavy}\ding{51}}}
\providecommand{\mrNo}{{\large\color{black!55}\ding{55}}}
\begin{table}[ht]
\centering
\footnotesize
\caption{\textbf{In point estimates, each scientist rates claims that pass more of the audit as more credible.} First ratings, each weighted by its stratum's size over the number of that stratum's claims the scientist rated. Holdout: passed ({\normalsize\mrYes}) or failed ({\normalsize\mrNo}) the individual holdout test ($p\le0.10$). BY: retained at level 0.10.}
\label{tab:app-experts-by-scientist}
\begin{tabular}{l cc c ccc}
\toprule
\rowcolor{apxHead}\textbf{Scientist} & \textbf{Holdout} & \textbf{BY} & \textbf{Rated} & \textbf{Convincing (1--5)} & \textbf{Believed real} & \textbf{Interest (1--5)} \\
\midrule
1 & \mrNo & \mrNo & 18 & 1.87 & 27\% & 3.23 \\
 & \mrYes & \mrNo & 16 & 3.32 & 38\% & 3.37 \\
 & \mrYes & \mrYes & 16 & 3.99 & 69\% & 3.11 \\
\midrule
2 & \mrNo & \mrNo & 18 & 1.52 & 0\% & 2.82 \\
 & \mrYes & \mrNo & 16 & 2.51 & 13\% & 3.81 \\
 & \mrYes & \mrYes & 16 & 3.77 & 53\% & 3.63 \\
\midrule
3 & \mrNo & \mrNo & 17 & 1.49 & 13\% & 3.14 \\
 & \mrYes & \mrNo & 17 & 2.50 & 23\% & 3.19 \\
 & \mrYes & \mrYes & 16 & 3.12 & 43\% & 3.50 \\
\bottomrule
\end{tabular}
\end{table}

\end{document}